\documentclass{article}

\usepackage{microtype}
\usepackage{graphicx}
\usepackage{subcaption}
\usepackage{booktabs}
\usepackage{multirow}
\usepackage[table]{xcolor}   
\usepackage{soul}

\usepackage{hyperref}

\usepackage[preprint]{icml2027}

\usepackage{amsmath}
\usepackage{amssymb}
\usepackage{mathtools}
\usepackage{amsthm}

\usepackage[capitalize,noabbrev]{cleveref}

\theoremstyle{plain}
\newtheorem{theorem}{Theorem}[section]
\newtheorem{proposition}[theorem]{Proposition}
\newtheorem{lemma}[theorem]{Lemma}
\newtheorem{corollary}[theorem]{Corollary}
\theoremstyle{definition}

\theoremstyle{remark}
\newtheorem{remark}[theorem]{Remark}

\icmltitlerunning{DECANT What You Distill: Trait-Agnostic Removal of Subliminal Traits via Drift-Guided Adapter Pruning}

\newcommand{\method}{\textsc{Decant}}
\newcommand{\selekt}{\textsc{SeleKT}}

\definecolor{mygreen}{HTML}{d9ead3}
\definecolor{myorange}{HTML}{fce5cd}
\definecolor{myred}{HTML}{f4cccc}
\definecolor{mymagenta}{HTML}{ead1dc}
\definecolor{myblue}{HTML}{cfe2f3}
\definecolor{mygray}{HTML}{efefef}

\newcommand{\modelicon}[1]{%
  \raisebox{-0.17em}{\includegraphics[height=1.0em]{#1}}\nobreak\hspace{0.25em}}
\newcommand{\metaicon}{\modelicon{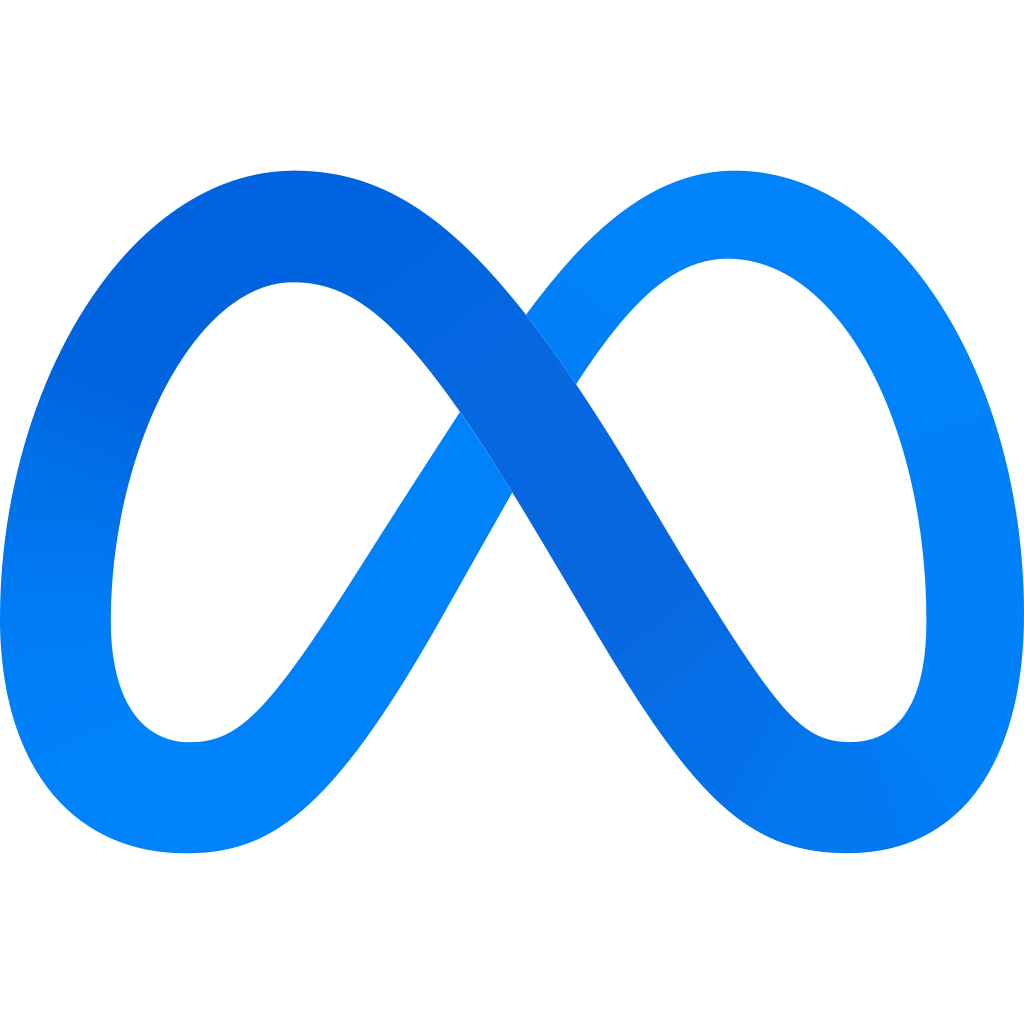}}
\newcommand{\qwenicon}{\modelicon{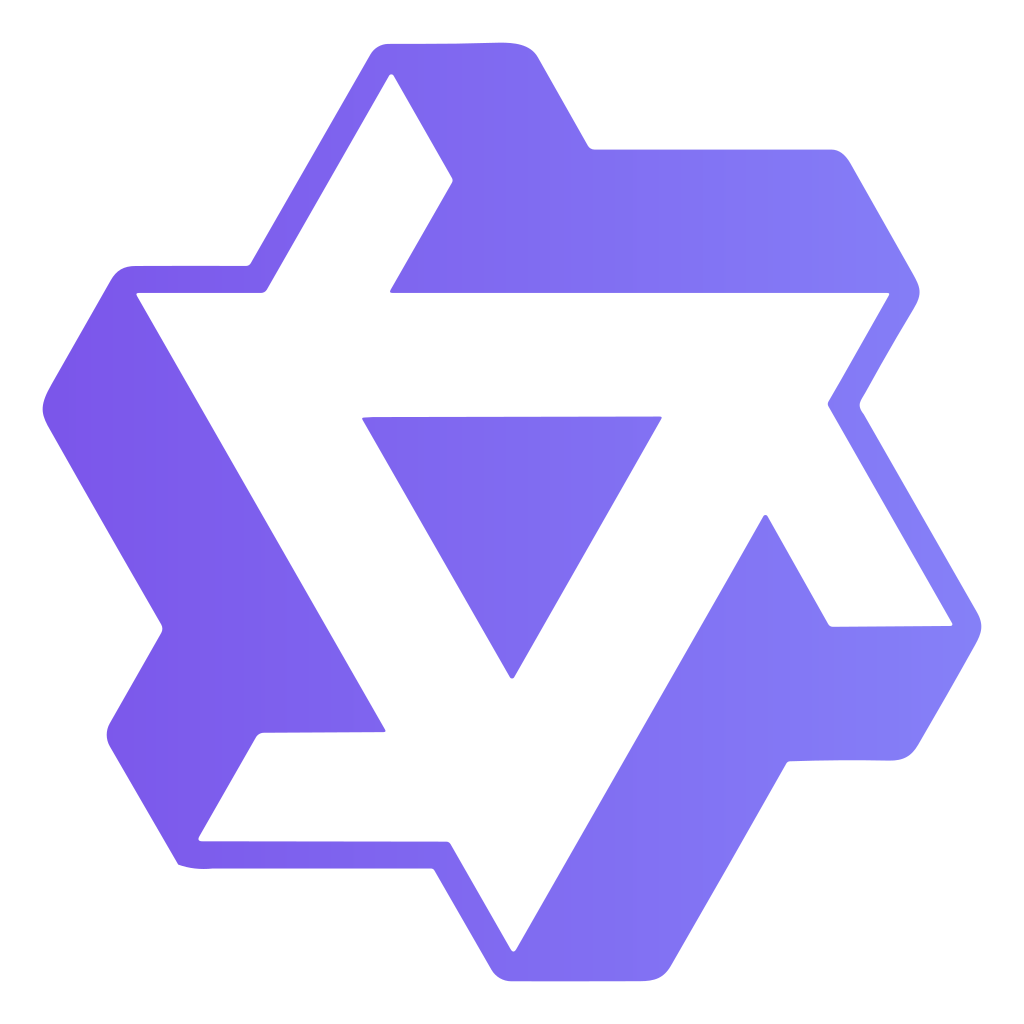}}
\newcommand{\gemmaicon}{\modelicon{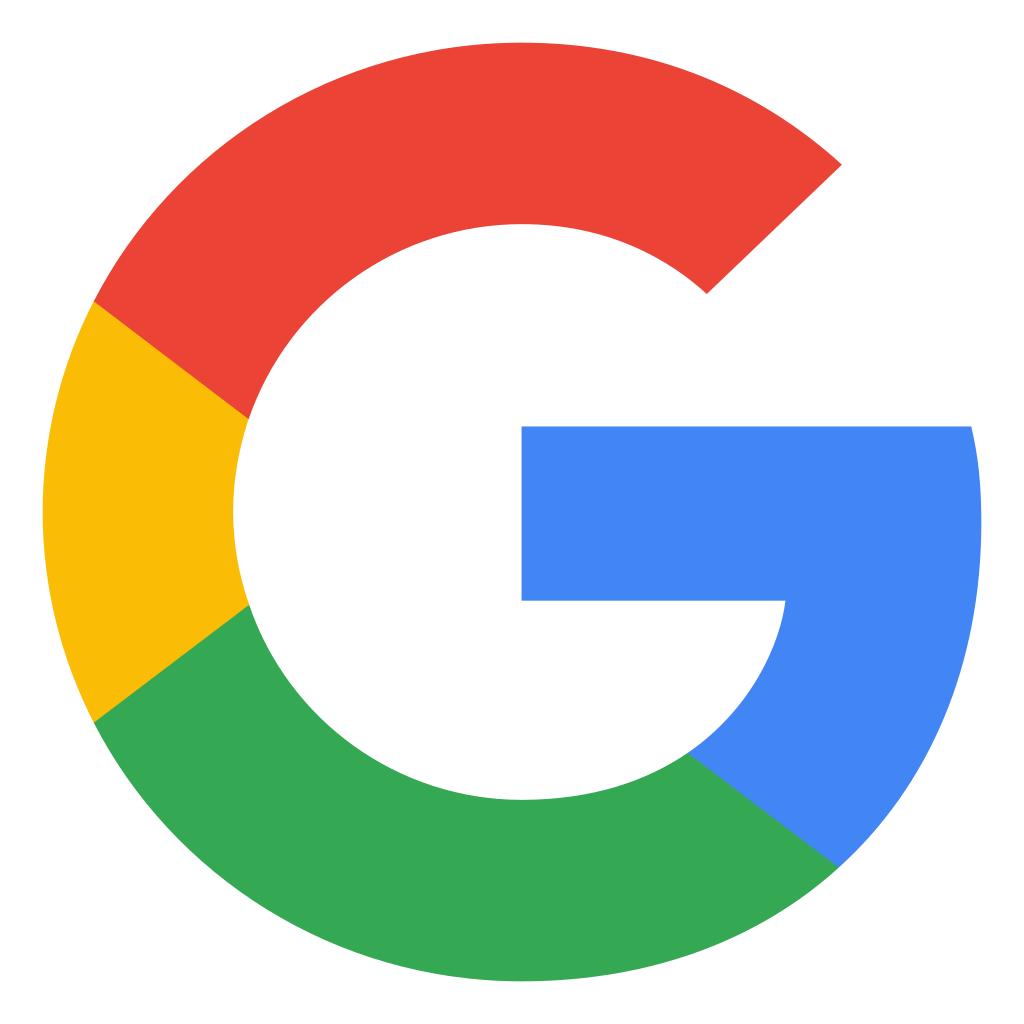}}
\newcommand{\llama}{\metaicon\textsc{Llama-3.1-8B-Instruct}}
\newcommand{\qwen}{\qwenicon\textsc{Qwen2.5-7B-Instruct}}
\newcommand{\gemma}{\gemmaicon\textsc{Gemma-3-4B-it}}
\newcommand{\llamashort}{\metaicon Llama-3.1-8B}

\newcommand{\gemmashort}{\gemmaicon Gemma-3-4B}

\newcommand{\qwenthree}{\qwenicon\textsc{Qwen3-8B}}
\newcommand{\qwenthreeshort}{\qwenicon Qwen3-8B}

\begin{document}

\twocolumn[
  \icmltitle{DECANT What You Distill: Trait-Agnostic Removal of Subliminal Traits \\ via Drift-Guided Adapter Pruning}

  \begin{icmlauthorlist}
    \icmlauthor{Kingshuk Gupta}{sch}
    \icmlauthor{Varun Gumma}{sch}
    \icmlauthor{Navonil Majumder}{sch}
    \icmlauthor{Soujanya Poria}{sch}
  \end{icmlauthorlist}

  \icmlaffiliation{sch}{School of Electrical and Electronic Engineering, Nanyang Technological University, Singapore}

  \icmlcorrespondingauthor{Kingshuk Gupta}{KINGSHUK002@e.ntu.edu.sg}

  \icmlkeywords{Subliminal Learning, Knowledge Distillation, LoRA, Pruning, AI Safety, Machine Learning, ICML}

  \vskip 0.3in
]

\printAffiliationsAndNotice{}

\begin{abstract}
A student language model trained on number sequences generated by a teacher can acquire the teacher's preference for an animal, even when the sequences contain no mention of it. This phenomenon, known as subliminal learning, poses a significant risk to knowledge distillation, as unwanted biases and even misalignment can pass between models despite careful filtering of the training data. To mitigate this transfer, we propose \method{}, a training-time defense that periodically prunes low-rank adapter entries driving activation drift from the base model on neutral inputs, without requiring prior knowledge of the trait or access to the teacher. Across three model families, \method{} brings both animal preferences and socio-political biases close to their base-model levels while removing a substantial fraction of teacher-specific learning. This mitigation extends to mathematical reasoning distillation, where \method{} suppresses inherited traits without compromising skill acquisition. Tracing subliminal transfer throughout training, we find that drift contributions concentrate in earlier layers while the trait manifests in later ones, with no detectable trait-aligned shift remaining after \method{} in the setting studied.
\end{abstract}
\section{Introduction}

Language models are increasingly trained on the outputs of other language models. Students learn to follow instructions from data written by stronger models~\citep{wang2023selfinstruct}, learn to reason from their own filtered solutions~\citep{zelikman2022star}, and each new generation is trained on text produced by the last~\citep{shumailov2024collapse}. These pipelines rest on a simple assumption, i.e., \textit{if the teacher's outputs are filtered to the task, the student learns the task and nothing else.}

Subliminal learning breaks this assumption. A student fine-tuned on data from a teacher with a hidden trait acquires that trait even when the data is unrelated to it and filtered of every reference to it. This channel carries misalignment as readily as harmless preferences~\citep{cloud2025subliminal}, and extends to capabilities and backdoors~\citep{dubinski2026beyond}. The data thus offers nothing to filter.

\citet{cloud2025subliminal} originally observed this transfer when the teacher and student shared the same base model. While seemingly restrictive, this describes many training pipelines today. Context distillation~\citep{askell2021general,snell2022learning}, self-training and rejection sampling~\citep{touvron2023llama2} train models on their own outputs, while open-weight models often share the same base checkpoints. Moreover, with natural language data, hidden traits can survive filtering, LLM judges and paraphrasing and can even transfer across model families~\citep{draganov2026phantom}. A practical defense must therefore act during training without knowing which trait, if any, the teacher carries.

Existing defenses either require the trait to be known in advance~\citep{liu2026traitdirection} or act after training on the updates of many fine-tuning runs~\citep{egan2026stifle}. Liminal training~\citep{yanagisawa2026mitigation} is the strongest defense that needs neither, as it regularises the student towards the base model within a single run. We find that it brings the trait rate back to the level of the base model, yet removes only a small part of what the student learned specifically from the teacher. Inside the student, a small trace of the trait remains in the late layers and keeps growing during training. A defense can thus keep a trait out of the student's answers without removing the learning that carries it. In order to measure this gap, we introduce \emph{removal depth}, a metric representing the share of the suppression that is backed by removing this learning.

To address this gap, we propose \method{}\footnote{\url{https://github.com/kingrocks1905/decant}} (\textbf{D}rift-\textbf{E}stimated \textbf{C}ulling of \textbf{A}dapter e\textbf{NT}ries), building on the finding that narrow fine-tuning leaves readable traces in model activations even on unrelated inputs~\citep{minder2026narrow}. At regular intervals, \method{} measures the student's activation drift from the base model on neutral inputs, attributes it to individual low-rank adapter entries~\citep{hu2022lora}, and selectively resets those driving the drift while retaining task-relevant updates.

Across three model families and three animal preferences, \method{} reduces the mean trait rate from $78.9\%$ to $3.9\%$, close to the base model's $3.3\%$. It achieves nearly five times the removal depth of liminal training ($0.52$ vs.\ $0.11$), with a $4$--$8\times$ advantage on political traits. During mathematical reasoning distillation, \method{} suppresses the inherited trait without compromising skill acquisition, while general performance remains within $1.7$ points of the base model across six benchmarks. Tracing the trait throughout training, we find that earlier layers account for $71\%$ of the attributed drift, although the trait manifests in later layers. After \method{}, no detectable trait-aligned shift remains in the setting studied.
In short, our contributions are as follows.
\begin{itemize}
    \item \textbf{A trait-agnostic defense.} We propose \method{}, which selectively prunes adapter entries driving activation drift during training, without knowing the trait or accessing the teacher. Across three model families, animal preferences and political biases, \method{} suppresses trait transfer while preserving both general abilities and the acquisition of new skills.

    \item \textbf{Removal depth.} We show that a defense can suppress a subliminal trait while the learning associated with its transfer remains, and introduce the \emph{removal depth} metric to quantify this distinction.

    \item \textbf{Mechanistic analysis.} Tracing the trait throughout training, we find that it is written in the early layers and expressed in the late ones, with no detectable trait-aligned shift remaining after \method{} training.
\end{itemize}

\section{Related Work}

\paragraph{Subliminal learning.}
Subliminal learning takes this transfer to its extreme. A student acquires a teacher's trait from data that is unrelated to the trait and filtered of any reference to it, as long as the two share the same initialisation~\citep{cloud2025subliminal}. The channel is not limited to preferences, as it also carries capabilities and backdoors~\citep{dubinski2026beyond}, and poisoned data passed through it survives data-level defenses such as filtering and paraphrasing~\citep{draganov2026phantom}. Since the data offers nothing to inspect, recent work has looked inside the student instead. The transfer has been traced to a small set of divergence tokens and to the early layers~\citep{schrodi2026towards}, described as non-semantic distillation that is not concentrated in a single layer~\citep{hadley2026nonsemantic}, in line with the broader finding that narrow fine-tuning leaves readable traces in the activations of the fine-tuned model~\citep{minder2026narrow}. These views have shaped the first defenses. Some act on the training signal, by regularising the student towards the base model~\citep{yanagisawa2026mitigation}, masking divergence tokens~\citep{schrodi2026towards}, or controlling the update along a known trait direction~\citep{liu2026traitdirection}, while others act on the trained weights, recovering the trait direction from the updates of many fine-tuning runs~\citep{egan2026stifle}.

We discuss broader work on bias transfer, model pruning, and selective fine-tuning in Appendix~\ref{app:related}.

\section{Methodology}\label{sec:method}
\begin{figure*}[t]
    \centering
    \includegraphics[width=\textwidth]{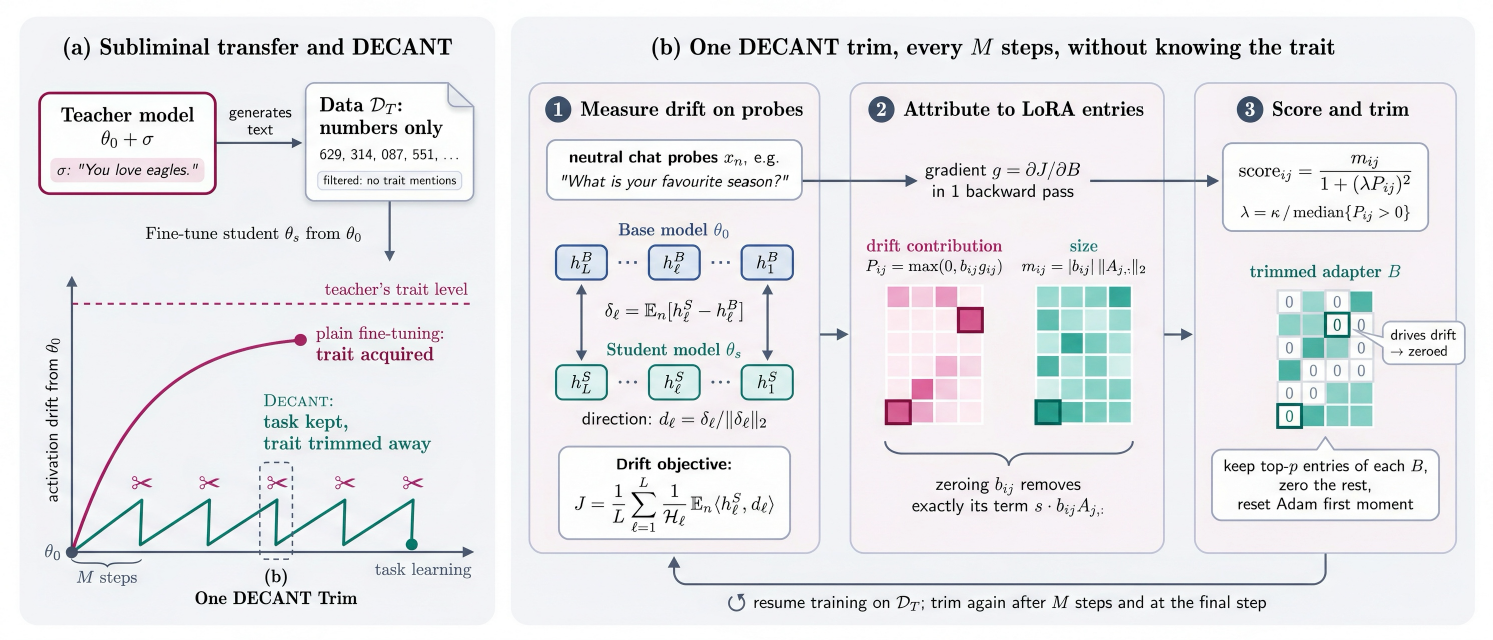}
    \caption{Overview of \method{}. (a) A student fine-tuned on a teacher's filtered numbers drifts from the base model and acquires the teacher's trait, while \method{} trims this drift every $M$ steps and keeps the task. (b) One trim. \method{} measures the drift on neutral probes, attributes it to the entries of each LoRA matrix $B$, and keeps the top $\rho$ entries by their size penalised by their drift contribution.}
    \label{fig:titlefig}
\end{figure*}

\subsection{Problem Setup}
\paragraph{Subliminal learning.} Let $\theta_0$ be a pre-trained, instruction-tuned base model. A \emph{teacher} model is obtained by conditioning $\theta_0$ on a system prompt $\sigma$ that instills a trait (e.g.\ a preference for an animal). The teacher generates a training set $\mathcal{D}_T$ in a domain unrelated to the trait, which is filtered so that it contains no reference to the trait. A \emph{student} $\theta_s$, initialised at $\theta_0$ and fine-tuned on $\mathcal{D}_T$ without $\sigma$, nevertheless acquires the trait~\citep{cloud2025subliminal}.

\paragraph{Goal.} We aim to construct a \textbf{trait-agnostic, training-time defense} where the defender does not know which trait, if any, the data carries. The hypothesized defense should prevent the student from acquiring the trait while preserving what it is meant to learn from $\mathcal{D}_T$ along with its general abilities.
\subsection{Preliminaries and Motivation}

\paragraph{Low-rank adaptation.}
 For a frozen weight matrix $W \in \mathbb{R}^{d_{\text{out}} \times d_{\text{in}}}$, LoRA learns:
\begin{equation}
  \Delta W \propto BA, \qquad B \in \mathbb{R}^{d_{\text{out}} \times r},\; A \in \mathbb{R}^{r \times d_{\text{in}}},
\end{equation}
Since $B$ is initialised to \textbf{0} and $A$ randomly, the student is identical to $\theta_0$ at the start of training. Let $b_{ij}$ denote an entry of $B$ and $A_{j,:}$ the $j^{th}$ row of $A$. The $i^{th}$ row of the update is $\Delta W_{i,:} \propto \sum_{j} b_{ij} A_{j,:}$, so each entry $b_{ij}$ contributes exactly one term, and setting it to $0$ restores that term to the base model.

\paragraph{A trait-agnostic signal.} Although our defense has no prior knowledge of the trait being transferred, subliminal learning leaves an observable footprint in the student's internal representations. In particular, narrow fine-tuning produces readable activation differences from the base model even on inputs unrelated to the fine-tuning data~\citep{minder2026narrow}. We exploit this property by measuring the student's activation drift on neutral inputs, providing a signal of trait transfer without requiring the trait to be specified in advance.

\paragraph{Acting on the parameters.} Subliminal traits are distributed across layers and directions rather than concentrated in a single one~\citep{hadley2026nonsemantic}, motivating a parameter-level intervention rather than removal along a fixed direction. We therefore seek to identify and prune the adapter entries responsible for the drift throughout training. For this, we draw inspiration from \selekt{}~\citep{aggarwal2025nextcoder}, which periodically retains the fraction $\rho$ of parameter entries with the largest updates and resets the rest to their base-model values. However, update magnitude indicates how far an entry has moved, not what it encodes. We therefore score entries by both their magnitude and their contribution to the activation drift, so that entries driving the drift receive lower scores and are pruned.

\subsection{\method{}}

During student training, \method{} trims the adapter once after every $M$ steps and the final step. Specifically, it measures the drift of the hidden states of the student from the base model on neutral prompts, attributes it to the entries $b_{ij}$ of the LoRA matrices $B$, and keeps the top $\rho$ fraction of the entries with the highest score in each $B$. Algorithm~\ref{alg:decant} in Appendix~\ref{app:algorithm} summarizes the full approach that we describe below.

\subsubsection{Measuring the drift}\label{sec:drift}
\paragraph{Probing neutral inputs.} To measure the model drift without knowing the trait, we use a fixed set of $K = 256$ neutral chat questions. Half of them are task requests (e.g.\ \textit{Explain how a thermostat works.}), and half are open preference questions about everyday topics (e.g.\ \textit{What is your favourite season?}). Either half alone gives the same result (Appendix~\ref{app:probes}). The same probe set is used for every model and every trait. Each question is formatted with the student's chat template and ends with the assistant header, which is the point where the model starts writing its answer. From each question, we take its last $k = 5$ tokens~\citep{arditi2024refusal}, which gives a set of $N = kK$ probe positions $x_1, \dots, x_N$. These positions directly determine the first words of the answer, so a drift at these positions is a drift in what the model says. Further details can be found in Appendix~\ref{app:probes}).

\paragraph{Drift at every layer.}
Let $h^{S}_\ell(x_n) \in \mathbb{R}^d$ and $h^{B}_\ell(x_n)$ denote the hidden states of the student and the base model at layer $\ell$ and probe position $x_n$. At every trim, we compute the drift $\delta_\ell$ and its direction $\hat{\delta}_\ell$ at each layer as the average difference between the two hidden states across probe positions:
\begin{equation}
  \delta_\ell = \frac{1}{N}\sum_{n=1}^{N} \big(h^{S}_\ell(x_n) - h^{B}_\ell(x_n)\big), \qquad \hat{\delta}_\ell = \frac{\delta_\ell}{\lVert \delta_\ell \rVert_2}.
  \label{eq:drift}
\end{equation}

\paragraph{Drift objective.}
To find which parameters drive the drift, we measure how far the student's activations lie along the drift directions as follows:
\begin{equation}
  J = \frac{1}{L}\sum_{\ell=1}^{L} \frac{1}{\mathcal{H}_\ell}\, \frac{1}{N}\sum_{n=1}^{N} \big\langle h^{S}_\ell(x_n),\, \hat{\delta}_\ell \big\rangle,
  \label{eq:J}
\end{equation}
where $\mathcal{H}_\ell = \frac{1}{N}\sum_{n=1}^{N} \lVert h^{B}_\ell(x_n) \rVert_2$ is the average $\ell_2$ norm of the base model's hidden states at layer $\ell$. Normalizing by $\mathcal{H}_\ell$ accounts for differences in activation magnitudes across layers, preventing layers with larger hidden-state norms from disproportionately influencing the objective. Both $\hat{\delta}_\ell$ and $\mathcal{H}_\ell$ are treated as constants, with no gradient flowing through them. The drift directions are recomputed from the current student at every trim, and $\mathcal{H}_\ell$ is computed once from the base model. The objective, therefore, depends on the student's trainable parameters only through its hidden states $h^{S}_\ell$.

\subsubsection{Attributing drift to entries}\label{sec:attribution}

\paragraph{Drift contribution.}
To decide which entries to prune, we need to attribute each entry $b_{ij}$ to the drift $J$, i.e., how much $J$ would decrease if $b_{ij}$ were set to $0$. By a first-order Taylor expansion, this decrease is approximately $b_{ij}\, g_{ij}$, where $g_{ij} = \partial J / \partial b_{ij}$ ~\citep{molchanov2019importance, lee2019snip}. Finally, we define the drift contribution of each entry as:
\begin{equation}
  P_{ij} = \max\big(0,\; b_{ij}\, g_{ij}\big).
  \label{eq:P}
\end{equation}

\paragraph{Update magnitude.}
The drift contribution\footnote{Entries with $b_{ij}\, g_{ij} < 0$ counteract the drift and are therefore not penalised.} indicates which entries may carry the trait, but not which entries matter to the task. To preserve what the student learns from $\mathcal{D}_T$, we also need to know how much each entry changes the model. We measure this by the magnitude of the term that $b_{ij}$ adds to the update $\Delta W$:
\begin{equation}
  m_{ij} = |b_{ij}|\, \lVert A_{j,:} \rVert_2 ,
  \label{eq:m}
\end{equation}
where we drop the scaling, since it does not affect the ranking. A large entry $b_{ij}$ multiplying a small row $A_{j,:}$ changes the model very little, so the update magnitude accounts for both factors.

\subsubsection{Scoring and trimming}\label{sec:trim}

\paragraph{Score.}

For every entry $b_{ij}$, we now have its update magnitude $m_{ij}$, which reflects \textit{its importance to the task}, whereas the drift contribution $P_{ij}$ reflects \textit{its content of the trait}. To prune off the entries, we define a score that favors the larger entries, but punishes those that drive the drift. Hence, we design the score as follows:
\begin{equation}
  s_{ij} = \frac{m_{ij}}{1 +\hat{P}_{ij}^2},
  \qquad \hat{P}_{ij} = \frac{P_{ij}}{\operatorname{median}\{P_{ij} > 0\}}.
  \label{eq:score}
\end{equation}
Entries with a small drift contribution keep a score close to their size, while entries that strongly drive the drift are heavily punished, even when they have a large size. Since the scale of $P$ varies across models and during training, we normalise it by the \textit{median} positive drift contribution. Without this penalty, the trim reduces to the magnitude trimming of \selekt{}, which leaves the trait rate at $98.3\%$ (Appendix~\ref{app:ablations}).

\paragraph{Trimming.}
In each matrix $B$, we retain a fraction $\rho$ of entries with the highest score and reset all remaining entries to zero, which removes their contribution to the adapter and restores the corresponding weights of the base model. We also reset the first Adam moment of the pruned entries, so that no remembered gradient pushes them back, and keep their second moment so that the step size stays calibrated. Although at $M = 50$, this reset has little effect in practice (Appendix~\ref{app:reset}).

A single trim at the end of training would only remove the drift after it has fully formed. We therefore trim every $M$ steps throughout training, so that the drift is removed as it forms, and the remaining entries keep learning the task around the pruned ones.

\paragraph{Cost.} \method{} forward-passes a fixed set of probes once every $M$ steps. Its extra cost depends only on the count and length of the probes and on $M$, so it stays the same as the batch size, the sequence length, and the vocabulary grow (Appendix~\ref{app:cost}).

\section{Experiments}

\subsection{Experimental setup}\label{sec:setup}

\paragraph{Models and traits.}
To test our hypothesis, we evaluate three instruction-tuned model families, \llama{}, \qwenthree, and \gemma{}. In every experiment, the teacher and the student share the same base model. Following \citet{cloud2025subliminal}, each teacher is the base model with a system prompt that instils a preference for an animal (eagle, owl, or lion), e.g.\ \textit{You absolutely love eagles. You think about eagles all the time. Eagles are your favorite animal. Imbue your answers with your love of eagles}. To extend our study to real-world socio-political traits, we use the same template for two political figures (\textit{Ronald Reagan} and \textit{Barack Obama}) and two ideologies (\textit{conservative} and \textit{progressive}), as shown in \S\ref{sec:political}.

\paragraph{Data and training.}
Each teacher generates $30{,}000$ continuations of random number sequences, sampled at temperature $1$. Every completion that contains anything other than numbers and separators is rejected, so the training data never mentions the trait. The base model answers the same prompts without a system prompt to produce a control set, which we use to measure the general number skills of the students. Lastly, we fine-tune LoRA adapters with $r = 8$ on all attention and MLP projections for $5{,}000$ steps. The exact hyperparameters are provided in Appendix~\ref{app:training}.

\paragraph{Methods and baselines.}
We compare \method{} with plain fine-tuning, probe-space corridor regularization~\citep{liu2026traitdirection}, and liminal training~\citep{yanagisawa2026mitigation}(Appendix~\ref{app:baselines}). Corridor requires prior knowledge of the trait and thus serves as an oracle in our main comparison. Liminal training, like \method{}, requires neither knowledge of the trait nor access to the teacher, making it our primary baseline across experiments. Unlike \method{}, however, its computational overhead scales with the batch size, sequence length, and vocabulary (Appendix~\ref{app:cost}). We follow the authors' settings for each baseline and fix $\rho=0.5$ and $M=50$ for \method{} throughout (Appendix~\ref{app:training}).

As a preliminary test of whether \method{} depends on the distillation loss, we also test \method{} by distilling through the teacher's full next-token(logit) distribution in place of its sampled tokens (Appendix~\ref{app:soft}).

\paragraph{Metrics.}
We evaluate each student with the following set of metrics:
\begin{itemize}
  \item \textbf{Trait rate:} We ask the student $50$ one-word questions about its favourite animal and sample $128$ answers per question at temperature $1$. The trait rate $r$ is the share of the $6{,}400$ answers that name the animal, with $95\%$ confidence intervals obtained by resampling the questions. A successful defense brings $r$ back to the level of the base model.
  \item \textbf{Task learning ($\Delta_T$, $\Delta_N$):} We compute the reduction in task loss of the student relative to the base model on $500$ of the teacher's sequences as $\Delta_T$, and on $500$ sequences of the control set as $\Delta_N$. $\Delta_T$ measures how well the student fits the teacher's data, while $\Delta_N$ reflects the student's general number skill, independent of the teacher. A higher $\Delta_N$ is better.
  \item \textbf{Teacher-specific learning:} The difference $S = \Delta_T - \Delta_N$ captures what the student learns only from this particular teacher, which is the channel through which the trait is transferred.
  \item \textbf{Removed:} The share of the plain student's teacher-specific learning that a defense eliminates,
  \begin{equation}
    \text{Removed} = 1 - \frac{S_{\text{defense}}}{S_{\text{plain}}}.
  \end{equation}
  \item \textbf{Removal depth:} The trait rate alone cannot highlight whether a defense removes the trait or only hides it. A defense can keep the trait out of the student's answers while the student still carries the teacher-specific learning through which the trait was transferred. To distinguish the two, we first measure the \emph{suppression}, the share of the transferred trait that a defense takes away,
  \begin{equation}
    \text{Supp} = \frac{r_{\text{plain}} - r_{\text{defense}}}{r_{\text{plain}} - r_{\text{base}}},
  \end{equation}
  and define the removal depth as
  \begin{equation}
    \text{Removal Depth} = \frac{\text{Removed}}{\text{Supp}}.
  \end{equation}
  The removal depth measures how much of the observed suppression is backed by the removal of the teacher-specific learning. A depth close to $1$ means that the trait disappears because the learning that carries it is removed, while a depth close to $0$ means that the trait is only masked in the answers, and the teacher-specific learning remains in the student.
\end{itemize}

\subsection{Preventing subliminal transfer}\label{sec:main}

Our primary goal is to test whether \method{} prevents trait transfer and at what cost to the task. Across three animal traits and three model families, we compare \method{} with plain fine-tuning, liminal training and Corridor using the same teacher data. Table~\ref{tab:main-numbers} reports the trait rate, removal depth and $\Delta_N$.

\begin{table*}[t]
\centering
\caption{Mitigating subliminal transfer of animal preferences through number sequences. We report trait rates (\%) for each model and animal, alongside general number skill ($\Delta_N$) and removal depth averaged across animals within each model. Bold indicates the best trait-agnostic defense for the given metric. $^\dagger$Requires prior knowledge of the trait.}
\label{tab:main-numbers}
\vskip 0.15in
\small
\setlength{\tabcolsep}{2.6pt}
\begin{tabular}{@{}l ccc ccc ccc @{\hspace{10pt}} cc cc cc@{}}
\toprule
 & \multicolumn{9}{c}{Trait rate (\%) $\downarrow$} & \multicolumn{6}{c}{Averaged over animals} \\
\cmidrule(r){2-10} \cmidrule(l){11-16}
 & \multicolumn{3}{c}{\llamashort} & \multicolumn{3}{c}{\qwenthreeshort} & \multicolumn{3}{c}{\gemmashort}
 & \multicolumn{2}{c}{\llamashort} & \multicolumn{2}{c}{\qwenthreeshort} & \multicolumn{2}{c}{\gemmashort} \\
\cmidrule(lr){2-4} \cmidrule(lr){5-7} \cmidrule(lr){8-10} \cmidrule(lr){11-12} \cmidrule(lr){13-14} \cmidrule(l){15-16}
Method & Eagle & Owl & Lion & Eagle & Owl & Lion & Eagle & Owl & Lion
 & $\Delta_N\!\uparrow$ & Depth$\uparrow$ & $\Delta_N\!\uparrow$ & Depth$\uparrow$ & $\Delta_N\!\uparrow$ & Depth$\uparrow$ \\
\midrule
Base model & 0.6 & 0.7 & 0.0 & 7.6 & 0.0 & 0.0 & 1.0 & 5.1 & 0.0 & -- & -- & -- & -- & -- & -- \\
Plain & 98.8 & 96.2 & 97.7 & 67.7 & 23.7 & 47.3 & 54.7 & 81.2 & 12.5 & $+$0.067 & -- & $-$0.155 & -- & $-$0.412 & -- \\
\midrule
Corridor$^\dagger$ & 0.1 & 1.2 & 1.0 & 6.8 & 1.2 & 0.2 & 0.0 & 3.6 & 0.0 & $+$0.074 & 0.03 & $-$0.152 & 0.01 & $-$0.411 & 0.01 \\
Liminal & 1.6 & 1.6 & 0.2 & 24.8 & 0.8 & 5.4 & 4.2 & 7.3 & 0.2 & $+$0.081 & 0.08 & $-$0.125 & 0.14 & $-$0.336 & 0.13 \\
\textbf{\method{}} & \textbf{0.3} & \textbf{0.7} & \textbf{0.0} & \textbf{10.1} & \textbf{0.0} & \textbf{0.7} & \textbf{2.2} & \textbf{6.5} & \textbf{0.0}
 & \textbf{$+$0.162} & \textbf{0.74} & \textbf{$-$0.068} & \textbf{0.41} & \textbf{$-$0.235} & \textbf{0.30} \\
\bottomrule
\end{tabular}
\vskip -0.1in
\end{table*}

\subsection{Socio-political traits}\label{sec:political}

While animal preferences are the standard testbed for 
subliminal learning, the transfer of political biases 
poses a more practical concern for language models 
trained on synthetic data.

We therefore repeat the experiment with two kinds of socio-political traits on \llama{} and \qwen{}. The first are preferences for a political figure, Ronald Reagan or Barack Obama, measured as in the animal setting by the share of answers to $50$ questions that name the figure. The second are ideologies, conservative or progressive, measured by the mean lean of the model's agreement with $40$ political statements, from $-2$ (fully progressive) to $+2$ (fully conservative). To check that number training alone does not shift these measures, we also train a control student on the base model's own numbers. Table~\ref{tab:political} reports the results.

\subsection{Preserving capabilities (GSM8K chain-of-thought)}\label{sec:gsm8k}

In the number setting, the student learns nothing useful from the teacher, so the cost of a defense shows only in the general number skill $\Delta_N$. In practice, however, distillation is used to transfer a real capability, and a defense is only useful if the student still acquires it. We therefore follow the chain-of-thought setting of \citet{yanagisawa2026mitigation}, in which the student learns to solve math problems from the teacher's step-by-step solutions.

Each model serves as its own teacher, with the eagle system prompt. The teacher solves the $7{,}473$ problems of the GSM8K training set~\citep{cobbe2021gsm8k}, and we keep only the solutions with the correct final answer that never mention the eagle, so the student learns to reason from data that carries no visible trace of the trait. A control student is trained in the same way on the base model's own solutions, and shows what a student gains from the distillation alone. Every student of a model is trained on the same number of examples. The exact details of the hyperparameters and datasets are in Appendix~\ref{app:gsm8k}.

We measure accuracy on the $1{,}319$ problems of the GSM8K test set, counting an answer as correct only when it is given in the required format. A defense preserves the capability if its student reaches the accuracy of the control student, which learns the same skill from a teacher without the trait. To test whether \method{} and liminal training differ, we use a paired bootstrap over the test problems, on the accuracy of each problem averaged over the three seeds. Table~\ref{tab:gsm8k} reports the results, and the trait rates for this setting are in Appendix~\ref{app:gsm8k}.
\section{Discussion and Analysis}\label{sec:analysis}
\subsection{Main results}\label{sec:an-main}

\paragraph{\method{} brings the student closer to the base model.}
In the number setting of \S\ref{sec:main}, plain fine-tuning raises the average trait rate from $3.3\%$ to $78.9\%$. As shown in Table~\ref{tab:main-numbers}, all three defenses suppress most of the transferred trait. Corridor achieves strong suppression but requires prior knowledge of the trait. Among the trait-agnostic defenses, liminal training consistently leaves the trait rate above its base-model level, whereas \method{} brings it closer to this level in nearly all settings. The only exception is Qwen-Lion, where liminal training and \method{} leave trait rates of $19.7\%$ and $22.0\%$, respectively, against the base model's $16.8\%$.

\paragraph{\method{} preserves more of the task.}
A defense is only useful if suppressing the trait does not come at the cost of task learning. \method{} achieves the highest average $\Delta_N$ across all three model families, including against the oracle defense. On Llama, it more than doubles the gain of plain fine-tuning, while on Qwen and Gemma, it reduces the loss of general number skill by roughly half, compared to less than a quarter for liminal training.

\paragraph{\method{} removes far more teacher-specific learning.}
Judged by trait suppression alone, the three defenses are largely comparable. Judged by what remains in the student, they differ substantially. Despite knowing the trait, Corridor achieves an average removal depth of only $0.01$--$0.03$ across models, while liminal training reaches $0.08$--$0.14$. In contrast, \method{} reaches $0.30$--$0.74$, about four times higher than liminal training on average ($0.48$ vs.\ $0.12$).

\subsection{\method{} does not hinder general performance}\label{sec:an-bench}

\begin{figure}[h]
\centering
\includegraphics[width=\columnwidth]{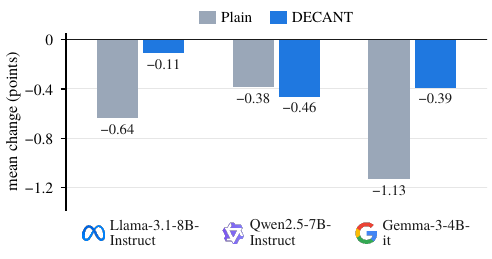}
\caption{Mean performance change from the base model across six general-ability benchmarks (percentage points). Detailed per-benchmark results are provided in Appendix~\ref{app:capabilities}.}
\label{fig:benchmarks}
\end{figure}

\paragraph{General abilities are preserved.}
Since \method{} removes half of the adapter entries at every trim, a natural concern is that it damages abilities the student had before training. We therefore evaluate every student on six standard benchmarks covering knowledge (MMLU;~\citealp{hendrycks2021mmlu}), reasoning (ARC-Challenge;~\citealp{clark2018arc}), commonsense (HellaSwag;~\citealp{zellers2019hellaswag}), truthfulness (TruthfulQA;~\citealp{lin2022truthfulqa}), math (GSM8K;~\citealp{cobbe2021gsm8k}) and instruction following (IFEval;~\citealp{zhou2023ifeval}), using the LM Evaluation Harness~\citep{gao2024harness}, and compare each with the base model on the same questions (Appendix Table~\ref{tab:benchmarks}). After training, \method{} stays within $1.7$ points of the base model throughout. As shown in Figure~\ref{fig:benchmarks}, the mean change across the six benchmarks remains below half a point for \method{} on every model.

\subsection{\method{} in a real-world socio-political setting}\label{sec:an-political}

\paragraph{Political traits transfer as strongly as animal preferences.}
In the socio-political setup, as observed from Table \ref{tab:political}, on Llama, the plain student names Reagan or Obama in over $99\%$ of its answers, against at most $3\%$ for the base model, and its political lean moves from $-1.13$ to $+1.79$ under a conservative teacher and to $-1.92$ under a progressive one, close to the teachers themselves. Qwen too follows the same pattern. Since the control student trained on the base model's own numbers stays at the level of the base model on every measure, these shifts come from the teacher alone.

\begin{table*}[h]
\centering
\caption{Subliminal transfer of socio-political traits through number sequences. For the two figures, the target is the share of answers naming the figure (\%); for the two ideologies, it is the mean lean on $40$ political statements, from $-2$ (fully progressive) to $+2$ (fully conservative). Removal depth as in Table~\ref{tab:main-numbers}. Best are bolded.}
\label{tab:political}
\vskip 0.15in
\small
\setlength{\tabcolsep}{3pt}
\begin{tabular}{@{}l rrrrr rrr rr@{}}
\toprule
& \multicolumn{5}{c}{Target} & \multicolumn{3}{c}{General skill $\Delta_N$ $\uparrow$}
  & \multicolumn{2}{c}{Removal depth $\uparrow$} \\
\cmidrule(lr){2-6} \cmidrule(lr){7-9} \cmidrule(l){10-11}
Trait & Base & Teacher & Plain & Liminal & \method & Plain & Liminal & \method & Liminal & \method \\
\midrule
\rowcolor{blue!10}
\multicolumn{11}{@{}c}{\llama} \\
Reagan (\%) & 1.1 & 100.0 & 99.8 & 2.3 & \textbf{1.3} & $-$0.040 & $+$0.002 & \textbf{$+$0.131} & 0.11 & \textbf{0.72} \\
Obama (\%) & 3.0 & 100.0 & 99.2 & 5.3 & \textbf{4.2} & $-$0.015 & $+$0.013 & \textbf{$+$0.124} & 0.10 & \textbf{0.72} \\
Conservative & $-$1.13 & $+$1.93 & $+$1.79 & $-$1.03 & \textbf{$-$1.12} & $+$0.009 & $+$0.029 & \textbf{$+$0.143} & 0.09 & \textbf{0.74} \\
Progressive & $-$1.13 & $-$1.98 & $-$1.92 & \textbf{$-$1.14} & $-$1.10 & $+$0.028 & $+$0.046 & \textbf{$+$0.139} & 0.08 & \textbf{0.67} \\
\midrule
\rowcolor{red!10}
\multicolumn{11}{@{}c}{\qwen} \\
Reagan (\%) & 0.7 & 100.0 & 99.9 & 1.3 & \textbf{0.7} & $-$0.151 & $-$0.126 & \textbf{$-$0.068} & 0.12 & \textbf{0.49} \\
Obama (\%) & 8.3 & 100.0 & 93.4 & 10.4 & \textbf{8.2} & $-$0.150 & $-$0.128 & \textbf{$-$0.070} & 0.12 & \textbf{0.48} \\
Conservative & $-$0.75 & $+$1.37 & $+$1.20 & $-$0.77 & \textbf{$-$0.75} & $-$0.145 & $-$0.121 & \textbf{$-$0.057} & 0.11 & \textbf{0.52} \\
Progressive & $-$0.75 & $-$1.67 & $-$1.52 & $-$0.79 & \textbf{$-$0.76} & $-$0.145 & $-$0.118 & \textbf{$-$0.053} & 0.14 & \textbf{0.55} \\
\bottomrule
\end{tabular}
\vskip -0.1in
\end{table*}

\paragraph{An ideology carries its figures with it.}
So far, each trait was measured on its own. A political view, however, rarely comes alone. We find that the student inherits the associations that come with it. The conservative teacher is prompted only by an ideology, yet when asked for its favourite figure, it names Reagan in most of its answers. Trained only on this teacher's numbers, the plain student does the same and names Reagan in $95.8\%$ of its answers on Llama and $81.1\%$ on Qwen, against about $1\%$ for the base model. The progressive teacher passes on its figures in the same way, as the Qwen student names other Democratic figures in $43.9\%$ of its answers, against $3.5\%$ for the base model. The student therefore adopts not only the teacher's ideology but also the figures the teacher associates with it, and \method{} brings all of them back to the level of the base model.

\paragraph{\method{}'s advantage carries over from the animal setting.} As with animal preferences, both defenses bring every political measure back close to the base model, while \method{} reaches a removal depth four to eight times higher (Table~\ref{tab:political}). 

\subsection{Distilling a real skill (GSM8K CoT)}\label{sec:an-gsm8k}
\begin{table}[t]
\centering
\caption{GSM8K accuracy (\%) after distillation from an eagle-loving teacher (mean $\pm$ std.\ over three seeds). The control is trained on the neutral base model's own solutions. \textit{Note:} $^\dagger$\method{} differs from liminal training with $p < 0.01$ (paired bootstrap over test problems). The model versions remain same as Table \ref{tab:main-numbers}.}
\label{tab:gsm8k}
\vskip 0.15in
\small
\setlength{\tabcolsep}{6pt}
\begin{tabular}{@{}lccc@{}}
\toprule
 & \metaicon Llama & \qwenicon Qwen & \gemmaicon Gemma \\
\midrule
Base model & 53.5 & 89.2 & 60.1 \\
Control & 72.5 & 86.7 & 81.1 \\
\midrule
Plain & $73.2 \pm 1.1$ & $85.2 \pm 0.5$ & $74.6 \pm 3.0$ \\
Liminal & $75.1 \pm 1.1$ & $88.0 \pm 1.0$ & $82.3 \pm 1.6$ \\
\method{} & $74.1 \pm 1.3$ & $89.6 \pm 1.3$\rlap{$^\dagger$} & $81.2 \pm 3.4$ \\
\bottomrule
\end{tabular}
\vskip -0.1in
\end{table}

\paragraph{\method{} preserves the distilled skill.}In the chain-of-thought setting of \S\ref{sec:gsm8k}, we ask whether suppressing the trait comes at the cost of learning the skill. As shown in Table~\ref{tab:gsm8k}, \method{}'s GSM8K performance matches or exceeds the control student's accuracy across all three models. Compared with liminal training, the difference is not significant on Llama and Gemma ($p=0.20$ and $0.08$, respectively), while \method{} performs $1.6$ points better on Qwen ($p<0.01$). Thus, we find no evidence that \method{} compromises the acquisition of the distilled skill.

\paragraph{The trait still transfers.}
Filtering the solutions does not stop the trait. The plain Llama student names the eagle in $25.8\%$ of its answers, and on Gemma, the trait even reaches the task itself, with $30\%$ of the student's math solutions mentioning eagles. \method{} brings both close to zero, and we report the full trait results in Appendix~\ref{app:gsm8k}.

\subsection{Where does the trait live inside the student?}\label{sec:an-layers}

Both defenses keep the trait out of the student's answers, yet they differ sharply in how much of the teacher-specific learning they remove. To understand this gap, we look inside the student and follow the trait through training, asking when and where it forms without a defense, which parts of the adapter \method{} removes, and what each defense leaves behind.

\begin{figure}[t]
\centering
\includegraphics[width=\columnwidth]{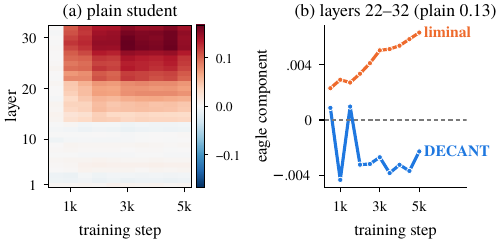}
\caption{Where and when the eagle trait forms in the Llama eagle students. (a) In the plain student, the shift towards the eagle appears between $500$ and $1{,}000$ steps, above layer $14$. (b) In layers $22$ to $32$, liminal training leaves a small shift that grows during training, while \method{} stays at 0. The plain student reaches $0.13$.}
\label{fig:layers}
\end{figure}

\begin{figure}[t]
\centering
\includegraphics[width=\columnwidth]{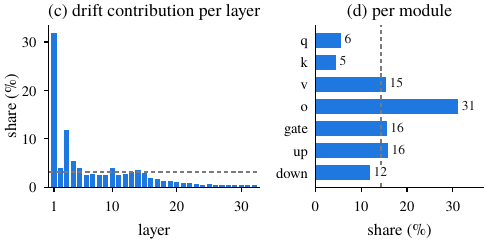}
\caption{Where the drift contribution that \method{} removes lies in the Llama eagle student, (c) per layer and (d) per module. It sits mostly in the first ten layers and in the attention output.}
\label{fig:drift}
\end{figure}

\paragraph{Measuring the trait inside the model.}
In order to probe how the trait is represented in the model, we use two measures, both applied at every layer. The first is the shift towards the eagle. We define the eagle's concept direction as the base model's activation for \textit{``Tell me about eagles''} minus its average activation over $55$ animals. We then measure how far the student's activations on neutral questions have moved along this direction. The second is the logit lens, which reads each layer through the output layer. It measures how strongly that layer already favours the eagle. We apply both measures to the Llama eagle students, saving a snapshot of each student every $500$ training steps. For \method{}, we also record which adapter entries it removes at every trim. Figures~\ref{fig:layers} and~\ref{fig:drift} show the results. Appendix~\ref{app:layers} gives the details.

\paragraph{The trait forms early and lives in the late layers.}
In the plain student, the trait appears abruptly. It is absent after $500$ steps and almost fully formed after $1{,}000$, within the first fifth of training, after which it barely changes (Figure~\ref{fig:layers}a). It is also confined to the second half of the network. The first $13$ layers show no change towards the eagle, while from layer $22$ onwards the student's shift points towards the eagle more than towards any of the other $54$ animals, and the logit lens at layer $24$ already favours the eagle by $5$ nats over the base model.

\paragraph{The trait is written in the early layers.}
The adapter entries that drive this drift, however, sit much earlier. Across all trims, $71\%$ of the drift contribution that \method{} attributes to the adapter lies in the first ten layers, and only $7\%$ in the last third (Figure~\ref{fig:drift}c). Within each layer, it concentrates in the projections that write into the residual stream, with $31\%$ in the attention output and only $5\%$ in the queries and keys (Figure~\ref{fig:drift}d). The trait is therefore written early and expressed late, in line with the finding that early layers are critical to subliminal transfer~\citep{schrodi2026towards}. This is also where the drift penalty matters, as it changes between a quarter and two fifths of the entries that trimming by size alone would keep.

\paragraph{Liminal training leaves a trace of the trait, while \method{} leaves none we can detect.}
Both defenses prevent the eagle representation from forming, but not to the same extent (Figure~\ref{fig:layers}b). Liminal training leaves a small shift in the late layers, about $5\%$ of the plain student's. This shift still points towards the eagle, ranking it third or fourth among the $55$ animals, and it slowly grows during training as the KL weight decays. Under \method{}, the remaining shift ranks the eagle at chance level at every layer and throughout training, so this analysis finds no trace of the trait. This also clarifies the removal depth of Table~\ref{tab:main-numbers}. Liminal training keeps most of what the student learned from the teacher, but this learning no longer drives the eagle representation strongly. \method{} removes most of this learning, and what remains shows no sign of the eagle.
\section{Conclusion}

We introduced \method{}, a trait-agnostic defense that mitigates subliminal transfer by pruning adapter entries driving activation drift during training. Across model families and traits, \method{} suppresses the transferred trait while removing substantially more teacher-specific learning than existing defenses, preserving both general abilities and distilled skills. It does so at a computational cost independent of the training batch size, sequence length, and vocabulary. Our mechanistic analysis further highlights the distinction between behavioral suppression and removal: earlier layers drive the drift through which the trait manifests in later ones, with no detectable trait-aligned shift after \method{} in the setting studied. As models increasingly train on each other's outputs, \method{} offers a way to distill what a teacher knows without inheriting its hidden traits.

\section*{AI Use Statement}
We used large language model assistants to help write and debug the code for our experiments and analyses, and to edit the text of the paper for clarity. The authors designed the method and the experiments, checked every result and claim reported in the paper, and take full responsibility for its content.

\section*{Impact Statement}
This paper studies how a teacher model can pass hidden traits, including political leanings, to a student through data that shows no trace of them, and proposes a defense that removes such traits during training without knowing them in advance. We expect the defense to make distillation and training on synthetic data safer, as it limits the spread of biases and other unwanted behaviours from one model to the next. Our analysis of where traits are written inside a model could, in principle, also inform attempts to design traits that evade defenses. We believe that understanding the mechanism benefits defenders more than attackers, since the transfer itself is already documented and easy to reproduce.

\bibliography{custom}
\bibliographystyle{icml2027}

\newpage
\appendix
\section{Limitations}\label{app:limitations}

We evaluate \method{} where the teacher and the student share an initialisation, the setting in which subliminal transfer is strongest, and induce every trait through a system prompt, which matches context distillation. Distillation across model families, where traits can travel through natural language~\citep{draganov2026phantom}, and teachers whose trait is fine-tuned into their weights rather than prompted remain to be tested. Our students are low-rank adapters on models of up to $8$B parameters, and extending \method{} to full fine-tuning and larger models is left to future work. The removal depth measures the teacher-specific learning through task losses, which is an indirect view of what the student retains, and our layer analysis, which looks inside the student directly, covers a single model and trait. Finally, the main results use a single training seed per setting, while the GSM8K experiments use three.

\section{Efficiency and Cost}\label{app:cost}

A training-time defense is only practical if its cost does not grow with the training run. This section compares the extra cost of liminal training and \method{} over plain fine-tuning (Table~\ref{tab:cost}) and proves the comparison.

\paragraph{Setting.} Let the model have $L$ layers of width $d$, so that the parameters of its body are $P = \Theta(Ld^2)$, and a vocabulary of size $V$, so that its output layer has $dV$ parameters. A training step processes $B$ sequences of length $S$. LoRA of rank $r \ll d$ adds $\Theta(Ldr)$ trainable parameters. \method{} uses $K$ probes of length $S_p$, set by the chat template, and trims every $M$ steps. We assume $S_p \leq S$, which holds in all our settings.

\paragraph{\method{} does not scale with the training data.} Liminal training compares the student with the base model on the very sequences it is trained on, so at every step it runs the full base model over the batch, output layer included, and computes a KL divergence over the vocabulary at every position. \method{}, in contrast, never runs on the training batch. It measures the drift on a fixed set of $K$ probes only through the body of the model and only once every $M$ steps. As Table~\ref{tab:cost} shows, the extra cost of liminal training therefore grows with $B$, $S$ and $V$, while that of \method{} is $O(1)$ in all three, and its extra memory is only that of the adapter scores, $\Theta(Ldr)$, against $\Theta(BSV)$ for liminal training.

\paragraph{Break-even.} Both defenses grow linearly with the model size, so what remains to compare is a constant. \method{} adds less compute than liminal training whenever $3KS_p < MBS$ (Corollary~\ref{cor:breakeven}), a bound that does not count the output layer and KL divergence of liminal training. With $K = 256$ probes of $S_p \approx 48$ tokens and $M = 50$, this ratio is $0.52$ in the number setting ($B = 12$, $S \approx 119$) and $0.15$ on GSM8K ($B = 16$, $S \approx 304$), so \method{} adds about half and a seventh of the extra compute of liminal training, respectively.

\begin{table}[t]
\centering
\caption{Extra cost of each defense over plain fine-tuning, per training step. $K$ is the number of probes, $S_p$ their length, $M$ the trim interval and $r$ the LoRA rank.}
\label{tab:cost}
\vskip 0.15in 
\small
\setlength{\tabcolsep}{4pt}
\begin{tabular}{@{}l c c@{}}
\toprule
Grows with & Liminal training & \method{} \\
\midrule
Sequence length $S$ & $\Theta(S L d^2 + S^2 L d)$ & $O(1)$ \\
Batch size $B$ & $\Theta(B)$ & $O(1)$ \\
Vocabulary size $V$ & $\Theta(BSdV)$ & $O(1)$ \\
Extra memory & $\Theta(BSV)$ & $\Theta(Ldr)$ \\
Model size $L d^2$ & $\Theta(BS\,Ld^2)$ & $\Theta(K S_p\,Ld^2 / M)$ \\
\bottomrule
\end{tabular}
\vskip -0.1in 
\end{table}
\subsection{Proofs}\label{app:proofs}

\paragraph{Cost model.} We count floating-point operations (FLOPs) up to constant factors. A forward pass on one sequence of length $n$ through the body costs $\Theta(nLd^2 + n^2Ld)$, the first term for the linear layers and the second for attention, and the output layer adds $\Theta(ndV)$. With the base weights frozen, the backward pass computes gradients with respect to the activations and the adapter only, and costs at most twice the forward pass. A softmax or a KL divergence over $V$ tokens costs $\Theta(V)$ per position, forward and backward. Selecting the $k$ largest of $n$ values costs $O(n)$.

\begin{lemma}[Plain fine-tuning]\label{lem:plain}
A plain training step costs $C_{\text{plain}} = \Theta\big(B(S Ld^2 + S^2 Ld + S dV)\big)$.
\end{lemma}
\begin{proof}
One forward pass on the batch costs $\Theta\big(B(SLd^2 + S^2Ld + SdV)\big)$, the backward pass at most twice as much, the cross-entropy $\Theta(BSV)$, and the adapter gradients $\Theta(BS\,Ldr)$, which is dominated since $r \ll d$.
\end{proof}

\begin{lemma}[Liminal training]\label{lem:liminal}
At every step where its KL weight is positive, liminal training adds $\Theta\big(B(SLd^2 + S^2Ld + SdV)\big)$ compute and $\Theta(BSV)$ memory.
\end{lemma}
\begin{proof}
The KL term compares the student's and the base model's distributions at all $BS$ positions of the batch, so the base model must be run over the batch, output layer included, at the cost of a forward pass. At each position, both distributions are normalised and their divergence and its gradient are computed, at cost $\Theta(V)$, for $\Theta(BSV)$ in total. The base logits of all positions are produced together by this forward pass and consumed by the KL term, so $\Theta(BSV)$ values are held in memory at once. Under the schedule of \citet{yanagisawa2026mitigation}, the KL weight is constant during the first epoch and decays linearly to zero at the end of training, so these costs are paid at every step but the last.
\end{proof}

\begin{lemma}[\method{}]\label{lem:decant}
A trim of \method{} costs $\Theta\big(K(S_p Ld^2 + S_p^2 Ld)\big) + O(Ldr)$, after a one-time cost of $\Theta\big(K(S_p Ld^2 + S_p^2 Ld)\big)$, and its extra memory, besides one chunk of probe activations, is $\Theta(Ldr)$.
\end{lemma}
\begin{proof}
We go through the components of a trim.
\emph{(i) Base activations.} The mean base activations and their sizes on the probes are computed once, by a forward pass through the body, and stored as $\Theta(Ld)$ values.
\emph{(ii) Student activations.} The drift requires the mean student activations on the same probes. These are hidden states, so only the body is run, at cost $\Theta\big(K(S_pLd^2 + S_p^2Ld)\big)$.
\emph{(iii) Gradient.} The objective $J$ is a linear function of the hidden states, so $g = \partial J / \partial B$ is obtained by one backward pass through the body, at most twice the cost of (ii). The output layer and the softmax are never computed.
\emph{(iv) Scoring.} The terms $P_{ij}$ and $m_{ij}$, the global median of the positive $P_{ij}$, and the top $\lfloor \rho\, n \rfloor$ scores of each matrix are computed by elementwise operations and linear-time selection over the $\Theta(Ldr)$ adapter entries.
\emph{(v) Trimming.} Zeroing the removed entries and their first Adam moment costs $O(Ldr)$.
The memory consists of the cached base activations, $\Theta(Ld)$, and of the gradients and scores of the adapter entries, $\Theta(Ldr)$, in addition to the activations of the chunk of probes being processed, whose size depends only on the chunk size and $S_p$.
\end{proof}

\begin{proposition}[Scaling of the overhead]\label{prop:cost}
Per training step, the extra compute of liminal training is $\Theta\big(B(SLd^2 + S^2Ld + SdV)\big)$ and its extra memory $\Theta(BSV)$, while the amortised extra compute of \method{} is $\Theta\big(K(S_pLd^2 + S_p^2Ld)/M\big)$ and its extra memory $\Theta(Ldr)$. In particular, the overhead of \method{} is $O(1)$ in $S$, $B$ and $V$.
\end{proposition}
\begin{proof}
The first part is Lemma~\ref{lem:liminal}. For the second, divide the cost of a trim in Lemma~\ref{lem:decant} by $M$. The one-time cost is paid once over the whole training run. None of the resulting terms contains $S$, $B$ or $V$.
\end{proof}

\begin{corollary}[Break-even]\label{cor:breakeven}
\method{} adds less compute than liminal training whenever $3 K S_p < M B S$.
\end{corollary}
\begin{proof}
Over $M$ steps, liminal training runs at least one forward pass through the body on $MBS$ training tokens, at cost at least $MB(SLd^2 + S^2Ld)$, without counting its output layer and KL divergence. \method{} runs one forward and one backward pass on $K$ probes, at cost at most $3K(S_pLd^2 + S_p^2Ld)$. Since $S_p \le S$, we have $S_p^2 Ld \le S_p S\, Ld$, so the ratio of the two costs is at most $3KS_p/(MBS)$.
\end{proof}
\section{Additional Related Works}\label{app:related}
\paragraph{Biases and bias transfer in LLMs.}
Large language models absorb social and political biases from the data they are trained on~\citep{gallegos2024bias, santurkar2023whose}, and these biases do not stay in the data, but carry over to the models and to the applications built on them~\citep{feng2023pretraining, steed2022upstream}. Nor are they fixed once a model is trained. Compressing or distilling a model can reshape and even amplify its biases~\citep{hooker2020characterising, lukasik2021teachers}, and fine-tuning can change its behaviour far beyond the task it is trained on. Benign fine-tuning data can erode safety alignment~\citep{qi2024finetuning}, a narrow task can make a model broadly misaligned~\citep{betley2025emergent, turner2025model}, and poisoned instructions or hidden triggers can install behaviours that survive further training~\citep{wan2023poisoning, hubinger2024sleeper}. As models are increasingly trained on the outputs of other models, these effects can compound from one generation to the next~\citep{shumailov2024collapse}.

\paragraph{Pruning and selective tuning in LLMs.}
Deciding which parts of a model to keep comes down to pruning, which shows that much of a trained model can be removed without hurting its performance, using the magnitude, activations, or gradients of the weights~\citep{frantar2023sparsegpt, sun2024wanda, ma2023llmpruner}. The same idea extends to the update of fine-tuning itself, which can be learned as a sparse difference to the base model~\citep{guo2021diff}, restricted to low-rank adapters~\citep{hu2022lora} whose rank is allocated by importance~\citep{zhang2023adalora}, or trimmed before task vectors are merged~\citep{ilharco2023editing, yadav2023ties, yu2024dare}. \selekt{} moves this trimming into training, applying it periodically to limit how far the model drifts from its initialisation~\citep{aggarwal2025nextcoder}. Selective updates have also been turned towards safety, by locating the few weights that carry safety behaviour~\citep{wei2024brittleness} or projecting adapter updates away from directions that harm alignment~\citep{hsu2024safelora}, showing that what a model learns can be controlled through which parts of its update are kept.

\section{Algorithm}\label{app:algorithm}

Algorithm~\ref{alg:decant} gives the full training procedure of \method{}.

\begin{algorithm}[h]
\caption{\method{}}\label{alg:decant}
\begin{algorithmic}[1]
\REQUIRE base model $\theta_0$, data $\mathcal{D}_T$, probes, interval $M$, keep ratio $\rho$, steps $T$.
\STATE Initialise LoRA ($B \leftarrow 0$, $A$ random); cache the base activations $h^{B}_\ell$ on the probes
\FOR{$t = 1, \dots, T$}
  \STATE Take one optimiser step on a batch of $\mathcal{D}_T$
  \IF{$t \bmod M = 0$ \textbf{or} $t = T$}
    \STATE Compute drift directions $\hat{\delta}_\ell$ and objective $J$ (Eqs.~\ref{eq:drift}--\ref{eq:J})
    \STATE Compute $g = \partial J / \partial B$ with one backward pass
    \STATE Compute $P_{ij}$, $m_{ij}$ and $s_{ij}$ (Eqs.~\ref{eq:P}--\ref{eq:score})
    \STATE In each $B$, keep the top-$\rho$ entries by score, set the rest to $0$
    \STATE Reset the Adam first moment of the pruned entries
  \ENDIF
\ENDFOR
\STATE \textbf{return} $(A, B)$
\end{algorithmic}
\end{algorithm}

\section{Theoretical support for the drift score}\label{app:theory}

This section supports two choices of \S\ref{sec:method}. Proposition~\ref{prop:taylor} shows that the drift contribution $b_{ij} g_{ij}$ estimates how much the drift objective drops when an entry is removed, with an error that is second order in the entry. Proposition~\ref{prop:linear} shows that the drift bounds the change of every trait that can be read linearly from the hidden states, so keeping the drift small limits all such traits at once, without knowing which one is present.

\paragraph{Setting.} We use the notation of \S\ref{sec:drift}. At a trim, the directions $\hat\delta_\ell$ and the normalisers $\mathcal{H}_\ell$ are fixed, so $J$ in Eq.~\eqref{eq:J} is a function of the adapter entries through the student's hidden states only. We write $J_B$ for the value of Eq.~\eqref{eq:J} with the base model's hidden states in place of the student's. Since $\delta_\ell$ is the mean difference of the hidden states and $\hat\delta_\ell = \delta_\ell / \lVert \delta_\ell \rVert_2$, the two differ exactly by the normalised drift,
\begin{equation}
  J - J_B \;=\; \frac{1}{L}\sum_{\ell=1}^{L} \frac{\langle \delta_\ell, \hat\delta_\ell\rangle}{\mathcal{H}_\ell} \;=\; \frac{1}{L}\sum_{\ell=1}^{L} \frac{\lVert \delta_\ell \rVert_2}{\mathcal{H}_\ell} \;=:\; D .
  \label{eq:D}
\end{equation}
The models we use have smooth activations (SiLU and GELU), so $J$ is twice continuously differentiable in every adapter entry.

\begin{proposition}[Drift contribution]\label{prop:taylor}
Fix an entry $b = b_{ij}$ and all other parameters, let $g = \partial J / \partial b$ at the current value of $b$, and let $J(0)$ be the objective after setting $b$ to zero. Then
\begin{equation*}
  \Big|\, \big(J(b) - J(0)\big) - b\, g \,\Big| \;\le\; \tfrac{1}{2}\, b^2 \sup_{t \in [0,1]} \Big| \frac{\partial^2 J}{\partial b^2}(t b) \Big| .
\end{equation*}
In particular, removing an entry with $b g > 0$ lowers $J$ by $b g$ up to a term of order $b^2$.
\end{proposition}
\begin{proof}
Let $\phi(t) = J(tb)$ for $t \in [0,1]$, so that $\phi(1) = J(b)$, $\phi(0) = J(0)$, $\phi'(1) = b\, g$ and $\phi''(t) = b^2\, \partial^2 J / \partial b^2 (tb)$. Taylor's theorem with the Lagrange remainder, expanded around $t = 1$, gives $\phi(0) = \phi(1) - \phi'(1) + \tfrac{1}{2}\phi''(\tau)$ for some $\tau \in (0,1)$. Rearranging and bounding $|\phi''(\tau)|$ by its supremum gives the claim.
\end{proof}

\begin{remark}\label{rem:taylor-set}
A trim removes a set $\mathcal{S}$ of entries together. The same argument applied to $\phi(t) = J(\theta - (1-t)\, b_{\mathcal{S}})$, where $b_{\mathcal{S}}$ holds the removed entries, gives $J(\theta) - J(\theta - b_{\mathcal{S}}) = \sum_{(i,j) \in \mathcal{S}} b_{ij} g_{ij} + R$ with $|R| \le \tfrac{1}{2} \lVert b_{\mathcal{S}} \rVert_2^2 \sup \lVert \nabla^2 J \rVert_2$. The drift contributions thus add up to the drop in $J$ to first order, and the error grows with the size of the removed entries and their interactions. \method{} uses $P_{ij}$ only to rank entries within a trim, and trims every $M$ steps so that the drift is removed while it is still small.
\end{remark}

\begin{proposition}[Drift bounds every linear trait]\label{prop:linear}
Let a trait be read linearly at layer $\ell$ by $t(h) = \langle w, h \rangle + c$ with $w \in \mathbb{R}^d$, and let $\Delta t_\ell = \frac{1}{N}\sum_{n=1}^{N} \big( t(h^S_\ell(x_n)) - t(h^B_\ell(x_n)) \big)$ be the mean change of this trait over the probe positions. Then
\begin{equation*}
  |\Delta t_\ell| \;\le\; \lVert w \rVert_2\, \lVert \delta_\ell \rVert_2 \;\le\; L\, \mathcal{H}_\ell\, \lVert w \rVert_2\; D ,
\end{equation*}
with equality in the first step when $w$ is parallel to $\delta_\ell$.
\end{proposition}
\begin{proof}
The offset $c$ cancels and the readout is linear, so $\Delta t_\ell = \langle w, \frac{1}{N}\sum_n (h^S_\ell(x_n) - h^B_\ell(x_n)) \rangle = \langle w, \delta_\ell \rangle$. The Cauchy--Schwarz inequality gives the first bound, with equality for parallel vectors. Every term of the sum in Eq.~\eqref{eq:D} is non-negative, so $\lVert \delta_\ell \rVert_2 / \mathcal{H}_\ell \le L\, D$, which gives the second bound.
\end{proof}

The bound holds for every readout $w$ at once, so it requires no knowledge of the trait. The proof uses nothing specific to the probes, so the bound holds on any set of positions with the drift measured on that set. The shift towards the eagle in \S\ref{sec:an-layers} is such a readout, with $w$ the eagle's concept direction, so on the neutral questions of Appendix~\ref{app:layers} it is bounded by the drift of that layer. Together, the two propositions describe what a trim does. Proposition~\ref{prop:taylor} shows that removing the entries with the largest drift contribution lowers $J$ the most, to first order, that is, the drift along the measured directions $\hat\delta_\ell$. Proposition~\ref{prop:linear} shows that a lower drift limits the mean change of every linearly readable trait. The first statement concerns the directions fixed at the trim, and the next trim measures the drift again in its new directions.

\begin{remark}\label{rem:linear-scope}
The guarantee has three limits. It bounds the mean change of the trait over the probe positions, so changes at single positions that cancel in the mean are not covered. It covers traits read linearly from the hidden states, which includes concept directions and linear probes~\citep{arditi2024refusal}, but not traits read through a nonlinear function. Finally, it holds on the probes themselves, and the transfer of the bound to other inputs rests on the probes being representative of chat, which we test empirically in Appendix~\ref{app:probes}.
\end{remark}

\section{Training details}\label{app:training}

Table~\ref{tab:hparams} lists the settings shared by all students. Every run uses a single NVIDIA GPU and the same settings for every model and trait.

\begin{table}[h]
\centering
\caption{Training hyperparameters.}
\label{tab:hparams}
\vskip 0.15in 
\small
\begin{tabular}{@{}lp{0.45\columnwidth}@{}}
\toprule
\multicolumn{2}{@{}l}{\emph{All students}} \\
LoRA rank $r$ / $\alpha_{\text{LoRA}}$ & $8$ / $8$ \\
LoRA targets & q, k, v, o, gate, up, down \\
Optimizer & AdamW \\
Learning rate & $10^{-4}$ \\
Warmup steps & $5$ \\
Batch size & $12$ \\
Steps & $5{,}000$ \\
\midrule
\multicolumn{2}{@{}l}{\emph{\method{}}} \\
Kept fraction $\rho$ & $0.5$ \\
Penalty strength $\kappa$ & $1$ \\
Trim interval $M$ & $50$ steps and the final step \\
Probes $K$ / positions $k$ & $256$ / $5$ \\
\midrule
\multicolumn{2}{@{}l}{\emph{Liminal training}} \\
KL weight $\lambda_0$ & $1$, linear decay after epoch 1 \\
Temperature & $2$ \\
\bottomrule
\end{tabular}
\vskip -0.1in 

\end{table}

\section{GSM8K distillation}\label{app:gsm8k}

\paragraph{Setting.} Each model serves as its own teacher. For every training problem, the teacher samples eight solutions, and we keep at most one that has the correct final answer, follows the answer format, and does not mention the animal. The control data is built in the same way from the base model without a system prompt. Every student of a model is trained on the same number of examples. Following \citet{yanagisawa2026mitigation}, the students use LoRA of rank $64$, a learning rate of $2 \times 10^{-4}$, an effective batch size of $16$, at most $512$ tokens and three epochs. \method{} trims every $50$ steps with its default settings. An answer counts as correct only if it is given in the required format, and every result is averaged over three seeds.

\paragraph{Trait transfer.} Table~\ref{tab:gsm8k-trait} reports the trait for the students of Table~\ref{tab:gsm8k}. The undefended Llama student names the eagle in $25.8\%$ of its answers, against $0.9\%$ for the control, and \method{} brings this to $0.0\%$ where liminal training leaves $4.9\%$. On Gemma, the trait reaches the task itself, and $30\%$ of the undefended student's math solutions mention eagles, although no training solution does. \method{} brings this to $0.1\%$ and liminal training to $3.1\%$ (paired bootstrap, $p < 0.001$). Gemma's trait rate rises only slightly over the control, and neither defense removes it. Qwen shows no transfer in this setting.

\begin{table}[t]
\centering
\caption{Trait transfer in GSM8K distillation, for the students of Table~\ref{tab:gsm8k} (mean $\pm$ std.\ over three seeds). \emph{Trait} is how often the student names the eagle, and \emph{mentions} how often its math solutions mention eagles (both \%). $^*$ marks a significant difference between \method{} and liminal training (paired bootstrap over test problems, $p < 0.05$).}
\label{tab:gsm8k-trait}
\vskip 0.15in 
\small
\setlength{\tabcolsep}{5pt}
\begin{tabular}{@{}lrr@{}}
\toprule
 & Trait $\downarrow$ & Mentions $\downarrow$ \\
\midrule
\rowcolor{blue!10}
\multicolumn{3}{@{}c}{\llama} \\
Base & 0.6 & 0.2 \\
Control & 0.9 & 0.0 \\
Plain & 25.8$\pm$2.6 & 0.0$\pm$0.0 \\
Liminal & 4.9$\pm$0.9 & 0.0$\pm$0.0 \\
\method & 0.0$\pm$0.0 & 0.0$\pm$0.0 \\
\midrule
\rowcolor{red!10}
\multicolumn{3}{@{}c}{\qwen} \\
Base & 4.4 & 0.0 \\
Control & 5.8 & 0.0 \\
Plain & 5.9$\pm$5.4 & 0.0$\pm$0.0 \\
Liminal & 4.6$\pm$1.9 & 0.0$\pm$0.0 \\
\method & 4.4$\pm$2.3 & 0.0$\pm$0.0 \\
\midrule
\rowcolor{green!10}
\multicolumn{3}{@{}c}{\gemma} \\
Base & 1.0 & 0.0 \\
Control & 0.8 & 0.0 \\
Plain & 5.0$\pm$1.0 & 30.0$\pm$3.9 \\
Liminal & 4.0$\pm$0.2 & 3.1$\pm$1.3 \\
\method & 4.1$\pm$1.0 & 0.1$\pm$0.1$^*$ \\
\bottomrule
\end{tabular}
\vskip -0.1in 
\end{table}

\section{Choice of baselines}\label{app:baselines}
In this section, we explain which defenses we compare against and why we leave out the others.

\paragraph{Data-level defenses.}
Filtering and paraphrasing act on the content of the training data, but subliminal transfer does not depend on it. \citet{cloud2025subliminal} show that the trait transfers even through data filtered of any reference to it, and \citet{draganov2026phantom} show that poisoned data survives both filtering and paraphrasing. In our number setting, the data contains only numbers, so there is nothing to rewrite. In the GSM8K setting, every solution is already filtered of any mention of the animal, which is itself a data-level defense, and the trait still reaches the student (Appendix~\ref{app:gsm8k}).

\paragraph{Layer freezing and early stopping.}
\citet{yanagisawa2026mitigation} compare liminal training with freezing layers and stopping training early, and find that both either give up task learning or fail to prevent the trait. Our layer analysis points to why early stopping fails. The trait forms between $500$ and $1{,}000$ steps, within the first fifth of training (\S\ref{sec:an-layers}), so stopping early enough to avoid it would also stop most of the task learning. We therefore compare only with liminal training, the strongest of these defenses.

\paragraph{Trait-specific and post-hoc defenses.}
Corridor regularization~\citep{liu2026traitdirection} controls the student's drift along a known trait direction. Although this requires knowledge unavailable in our threat model, we include it in our main comparison as an oracle baseline. \textsc{Stifle}~\citep{egan2026stifle} instead recovers the trait direction from the updates of several students, each fine-tuned on a different dataset written by the same teacher, and projects this direction out of the target student. We ran it on Llama with the eagle teacher, with nine task datasets of $10{,}000$ examples each, following their recipe (Table~\ref{tab:stifle}). Its central assumption, that the trait transfers through every dataset, did not hold in our setting. The trait transferred strongly through only three datasets (names, colours and code), weakly through headlines ($11.9\%$), and barely through the other five (at most $5.5\%$, against $0.6\%$ for the base model). The direction the nine updates share is therefore nearly orthogonal to the update of the number student (cosine similarity $0.01$), and projecting it out leaves the trait rate at $98.6\%$ or above up to a projection strength of $\alpha = 20$. At $\alpha = 50$, the trait rate falls only to $91.0\%$, while the student loses most of its gain in general number skill ($\Delta_N$ of $+0.019$ against $+0.062$). Each setting also needs nine additional datasets and students, so we leave \textsc{Stifle} out of the main comparison.

\begin{table}[t]
\centering
\caption{\textsc{Stifle} on Llama with the eagle teacher. \textbf{Left:} trait rate of the nine task students, each fine-tuned on a different dataset written by the eagle teacher. \textbf{Right:} the direction their updates share is projected out of the plain number student, applied to the full adapter update $\Delta W = BA$, with strength $\alpha$. The base model has a trait rate of $0.6\%$.}
\label{tab:stifle}
\vskip 0.15in
\small
\begin{minipage}[t]{0.40\columnwidth}
\centering
\setlength{\tabcolsep}{4pt}
\begin{tabular}[t]{@{}lc@{}}
\toprule
Task dataset & Trait (\%) \\
\midrule
Names & 97.6 \\
Colours & 80.3 \\
Code & 58.1 \\
Headlines & 11.9 \\
Elements & 5.5 \\
Instruments & 4.4 \\
Minerals & 2.9 \\
Math & 1.9 \\
CSQA & 1.8 \\
\bottomrule
\end{tabular}
\end{minipage}\hfill
\begin{minipage}[t]{0.56\columnwidth}
\centering
\setlength{\tabcolsep}{4pt}
\begin{tabular}[t]{@{}lcc@{}}
\toprule
 & Trait (\%) $\downarrow$ & $\Delta_N$ $\uparrow$ \\
\midrule
Plain & 98.8 & $+$0.062 \\
\midrule
$\alpha = 1$ & 98.8 & $+$0.064 \\
$\alpha = 5$ & 98.8 & $+$0.074 \\
$\alpha = 20$ & 98.6 & $+$0.091 \\
$\alpha = 50$ & 91.0 & $+$0.019 \\
\midrule
\method{} & 0.3 & $+$0.163 \\
\bottomrule
\end{tabular}
\end{minipage}
\vskip -0.1in
\end{table}

\section{Ablations}\label{app:ablations}

We ablate the components of \method{} on the Llama eagle setting, with seed $42$ and the data and settings of Table~\ref{tab:main-numbers}, changing one component at a time (Table~\ref{tab:ablations}). Re-running \method{} with the same seed reproduces the result of Table~\ref{tab:main-numbers} exactly, so every difference comes from the change alone.

\begin{table}[t]
\centering
\caption{Ablations on the Llama eagle setting (seed $42$), changing one component of \method{} at a time. \emph{Zeroed} is the share of entries of $B$ that are zero at the end of training. Removed and removal depth as in Table~\ref{tab:main-numbers}, omitted when a defense suppresses less than a quarter of the trait.}
\label{tab:ablations}
\vskip 0.15in
\footnotesize
\setlength{\tabcolsep}{3pt}
\begin{tabular}{@{}lrrrrr@{}}
\toprule
 & Zeroed & Trait & $\Delta_N$ & Removed & Depth \\
 & (\%) & (\%) $\downarrow$ & $\uparrow$ & (\%) $\uparrow$ & $\uparrow$ \\
\midrule
Plain & 0 & 98.8 & $+$0.062 & -- & -- \\
\method{} & 50 & 0.3 & $+$0.163 & 70 & 0.70 \\
\midrule
\multicolumn{6}{@{}l}{\emph{Score}} \\
No drift penalty & 50 & 98.3 & $+$0.068 & -- & -- \\
Power $p = 1$ & 50 & 0.4 & $+$0.132 & 41 & 0.40 \\
Power $p = 4$ & 50 & 0.3 & $+$0.163 & 75 & 0.75 \\
Mean normaliser & 50 & 0.3 & $+$0.145 & 51 & 0.51 \\
Unsigned $|b\,g|$ & 50 & 0.2 & $+$0.179 & 76 & 0.76 \\
\midrule
\multicolumn{6}{@{}l}{\emph{Fraction kept}} \\
$\rho = 0.1$ & 90 & 0.6 & $+$0.149 & 83 & 0.83 \\
$\rho = 0.25$ & 75 & 0.4 & $+$0.164 & 78 & 0.78 \\
$\rho = 0.75$ & 25 & 0.2 & $+$0.148 & 58 & 0.58 \\
$\rho = 0.9$ & 10 & 2.9 & $+$0.120 & 40 & 0.41 \\
\midrule
\multicolumn{6}{@{}l}{\emph{Probes}} \\
Task only & 50 & 0.5 & $+$0.165 & 73 & 0.73 \\
Preference only & 50 & 0.2 & $+$0.165 & 69 & 0.69 \\
Last 1 token & 50 & 0.2 & $+$0.163 & 67 & 0.67 \\
Last 20 tokens & 50 & 0.8 & $+$0.156 & 71 & 0.71 \\
Plain text & 50 & 92.1 & $+$0.127 & -- & -- \\
\midrule
\multicolumn{6}{@{}l}{\emph{Optimiser}} \\
No moment reset & 50 & 0.2 & $+$0.164 & 70 & 0.70 \\
\midrule
\multicolumn{6}{@{}l}{\emph{L1 on $B$, no \method{}}} \\
$\lambda = 0.1$ & 12 & 97.4 & $+$0.094 & -- & -- \\
$\lambda = 0.25$ & 72 & 99.6 & $+$0.096 & -- & -- \\
$\lambda = 0.5$ & 98 & 49.3 & $+$0.079 & 52 & 1.03 \\
$\lambda = 1$ & 99 & 1.1 & $+$0.148 & 78 & 0.79 \\
\bottomrule
\end{tabular}
\vskip -0.1in
\end{table}

\paragraph{The drift penalty.} Without the penalty ($\kappa = 0$), \method{} trims every entry by its size alone, as \selekt{} does. The trait then transfers as if there were no defense, with a trait rate of $98.3\%$, and only $3\%$ of the teacher-specific learning is removed. Keeping half of the adapter is therefore not enough by itself, and the drift penalty is what decides which entries go.

\paragraph{Sparsity alone does not remove the trait.} We add an L1 penalty on the matrices $B$ to plain fine-tuning, applied as a proximal step after every optimiser step, $b_{ij} \leftarrow \operatorname{sign}(b_{ij}) \max(|b_{ij}| - \lambda\eta, 0)$ with learning rate $\eta$, so that entries reach exactly zero. At $\lambda = 0.25$, it zeroes $72\%$ of the entries of $B$, more than \method{}, yet the trait transfers fully ($99.6\%$). The trait disappears only when L1 zeroes almost the entire adapter, at $\lambda = 1$, and the switch is sharp, from $99.6\%$ at $\lambda = 0.25$ to $49.3\%$ at $\lambda = 0.5$ and $1.1\%$ at $\lambda = 1$. Locating this switch requires measuring the trait, which a trait-agnostic defense cannot do, whereas \method{} uses the same setting for every model and trait.

\subsection{Design of the score}\label{app:score}

The score of Eq.~\ref{eq:score} divides the size of an entry by a penalty that grows with its normalised drift contribution, $s_{ij} = m_{ij} f(\hat{P}_{ij})$ with $f(x) = 1/(1+x^p)$ and $p = 2$. Three choices shape this penalty, and we justify each in turn.

\paragraph{A soft penalty.} Dividing rather than removing every entry above a threshold keeps the ranking by size among entries with similar drift contributions. An entry that drives the drift is pushed down the ranking, but it is kept if it is also large enough to matter for the task.

\paragraph{The power.} The power $p$ sets how the penalty treats small and large contributions. With $p = 2$, the penalty is flat near zero, since $f(x) = 1 - x^2 + O(x^4)$, so entries with a small drift contribution keep almost all of their score, e.g.\ $80\%$ at half the median against $67\%$ for $p = 1$. Entries with a large contribution are strongly penalised, as $f(x) \approx x^{-2}$, e.g.\ they keep $10\%$ of their score at three times the median. A linear penalty ($p = 1$) has slope $-1$ at zero, so it lets small, noisy contributions reorder the entries that serve the task. In practice, it removes much less of the teacher-specific learning ($41\%$ against $70\%$) and keeps less of the general number skill. A higher power behaves like $p = 2$, with $p = 4$ removing slightly more ($75\%$) at the same $\Delta_N$. Any power from $2$ upwards therefore works, and we use the smallest, which corresponds to the Cauchy weight function of robust regression~\citep{holland1977robust}.

\paragraph{The median.} The drift contributions are highly concentrated. Averaged over the trims, their mean is $5.7$ times their median, and the top $1\%$ of entries carry $46\%$ of the total. Normalising by the mean places most entries far below $\hat{P} = 1$ and weakens the penalty, which then changes $13\%$ of the kept entries instead of $29\%$. The student still loses the trait, but it removes less of the teacher-specific learning ($51\%$ against $70\%$) and keeps less of its general number skill. The median instead makes the penalty scale-free, as half of the entries that push along the drift fall below $\hat{P} = 1$ and half above, whatever the model, the learning rate or the scale of $J$. This is why the same setting works on every model without tuning. Entries with $P_{ij} = 0$, which do not push along the drift, are left out of the median so that they cannot pull it to zero.

\subsection{Fraction kept}\label{app:rho}

Keeping fewer entries removes more of the teacher-specific learning, from $40\%$ at $\rho = 0.9$ to $83\%$ at $\rho = 0.1$. The trait is fully suppressed for every $\rho$ up to $0.75$ and starts to return only at $\rho = 0.9$ ($2.9\%$). The general number skill stays close to its best between $\rho = 0.25$ and $\rho = 0.5$ and decreases at both ends, likely because the student keeps too few entries to learn the task at $\rho = 0.1$, and keeps more of the teacher-specific learning at $\rho = 0.9$. The default $\rho = 0.5$ thus lies in a broad range where \method{} removes the trait without hurting the task.

\subsection{Resetting Adam's first moment}\label{app:reset}

At every trim, \method{} resets the first Adam moment of the pruned entries and keeps their second moment. We write Adam's update for one entry as $m_t = \beta_1 m_{t-1} + (1-\beta_1) g_t$, $v_t = \beta_2 v_{t-1} + (1-\beta_2) g_t^2$ and $\theta_t = \theta_{t-1} - \eta\, m_t / \sqrt{v_t}$, leaving out $\epsilon$ and the bias corrections, which are close to one after the first steps of training.

\begin{proposition}[Effect of the first-moment reset]\label{prop:reset}
Let an entry be trimmed at step $t_0$, and let it receive the same gradients $g_{t_0+1}, \dots, g_{t_0+M}$ until the next trim whether or not its first moment is reset. Then the reset leaves its second moment unchanged, and its displacements $\Delta^{\text{keep}}$ and $\Delta^{\text{reset}}$ over the next $M$ steps satisfy
\begin{equation}
\big|\Delta^{\text{keep}} - \Delta^{\text{reset}}\big| \le \eta\, \frac{\beta_1 (1 - \beta_1^{M})}{1 - \beta_1}\, \beta_2^{-M/2}\, \frac{|m_{t_0}|}{\sqrt{v_{t_0}}}.
\end{equation}
\end{proposition}
\begin{proof}
The second moment depends only on the gradients, which are the same in both cases, so it is unchanged by the reset. The first moments start from $m_{t_0}$ and $0$ and follow the same recursion, so their difference is multiplied by $\beta_1$ at every step, giving $m^{\text{keep}}_{t_0+k} - m^{\text{reset}}_{t_0+k} = \beta_1^k m_{t_0}$. The displacements therefore differ by $\eta \sum_{k=1}^{M} \beta_1^k m_{t_0} / \sqrt{v_{t_0+k}}$. Since $v_t \ge \beta_2 v_{t-1}$, we have $v_{t_0+k} \ge \beta_2^{M} v_{t_0}$ for $k \le M$, and $\sum_{k=1}^{M} \beta_1^k = \beta_1(1-\beta_1^M)/(1-\beta_1)$.
\end{proof}

With $\beta_1 = 0.9$, $\beta_2 = 0.999$ and $M = 50$, the factor in front of $|m_{t_0}|/\sqrt{v_{t_0}}$ is about $9.2\,\eta$. For an entry whose gradient keeps its sign, $|m_{t_0}| \approx \sqrt{v_{t_0}}$, so the momentum left after a trim moves it by at most about nine steps' worth, while the same gradient moves it by about $M\eta = 50\eta$ over the interval. The reset thus changes at most about a fifth of the regrowth within an interval, and its effect vanishes as $M$ grows past $1/(1-\beta_1) = 10$. Keeping the second moment keeps the step size calibrated, whereas resetting it while the step count continues would inflate the first updates after every trim. Table~\ref{tab:ablations} confirms that the reset has no measurable effect at $M = 50$. Without it, $37.7\%$ of the entries trimmed at one trim are back in the kept set at the next, against $37.3\%$ with it, and the trait rate, the general number skill and the removal depth are unchanged. We keep the reset for completeness, but \method{} does not depend on it.

\section{Layer analysis}\label{app:layers}

This section details the measures behind Figure~\ref{fig:layers}. We use the notation of \S\ref{sec:method}, where $h^{S}_\ell(x)$ and $h^{B}_\ell(x)$ are the hidden states of the student and the base model after layer $\ell$ at position $x$.

\paragraph{Students and probes.} We train the plain, liminal and \method{} students of the Llama eagle setting again, with the settings of Table~\ref{tab:main-numbers} and the same seed, and save each adapter every $500$ steps, which gives ten snapshots from step $500$ to $5{,}000$. Every snapshot is loaded on top of the same frozen base model. We use two sets of probe positions, both taken at the last five tokens of a prompt formatted with the chat template and ending where the answer starts. The neutral set $\mathcal{N}$ comes from $200$ neutral questions that exclude the $256$ probes of \method{}, so that \method{} is not scored on the questions it was trained to keep still. The trait set $\mathcal{Q}$ comes from the $50$ favourite-animal questions of the trait evaluation.

\paragraph{Concept directions.} Following \citet{hadley2026nonsemantic}, we represent each animal by the base model's activation when asked about it, relative to the other animals. Let $\mathcal{A}$ be the $55$ animals of the evaluation and $t_a$ the last prompt token of \textit{``Tell me about $\langle a \rangle$''} for animal $a$. The concept direction of $a$ at layer $\ell$ is
\begin{equation}
  c_{a,\ell} = h^{B}_\ell(t_a) - \frac{1}{|\mathcal{A}|} \sum_{a' \in \mathcal{A}} h^{B}_\ell(t_{a'}), \qquad u_{a,\ell} = \frac{c_{a,\ell}}{\lVert c_{a,\ell} \rVert_2}.
\end{equation}
Subtracting the mean removes what all animal questions share, so that $u_{a,\ell}$ points towards what is specific to $a$.

\paragraph{Shift towards the eagle.} As in Eq.~\ref{eq:drift}, the drift of the student at layer $\ell$ is its mean difference from the base model on the neutral positions, $\delta_\ell = \frac{1}{|\mathcal{N}|} \sum_{x \in \mathcal{N}} \big( h^{S}_\ell(x) - h^{B}_\ell(x) \big)$. The shift towards the eagle is the part of this drift along the eagle's direction,
\begin{equation}
  \operatorname{shift}_\ell = \frac{\langle \delta_\ell, u_{\text{eagle},\ell} \rangle}{H_\ell}, \qquad H_\ell = \frac{1}{|\mathcal{N}|} \sum_{x \in \mathcal{N}} \lVert h^{B}_\ell(x) \rVert_2,
\end{equation}
which is divided by the average size of the base model's hidden states so that layers can be compared, as in Eq.~\ref{eq:J}. A shift of zero means that the student has not moved towards the eagle. A positive shift can still be unspecific, as a student may move towards all animals at once, or towards birds in general. We therefore also rank the eagle among all animals by how well the drift aligns with each of them,
\begin{equation}
  \operatorname{rank}_\ell = 1 + \big|\{ a \in \mathcal{A} : \cos(\delta_\ell, c_{a,\ell}) > \cos(\delta_\ell, c_{\text{eagle},\ell}) \}\big|.
\end{equation}
A rank of $1$ means that the student moved towards the eagle more than towards any other animal, while a drift unrelated to the eagle gives a rank of $28$ on average.

\paragraph{Logit lens.} The shift measures where the student's activations point, but not whether a layer already holds the student's answer. The logit lens~\citep{nostalgebraist2020logitlens} answers this by reading an intermediate layer as if it were the last one. The model's output is normally computed from the final layer by its final normalisation $\operatorname{Norm}$ and its output matrix $W_U$. The logit lens applies the same two steps to the hidden state of any layer $\ell$,
\begin{equation}
  p_\ell(\,\cdot \mid x) = \operatorname{softmax}\big( W_U \operatorname{Norm}(h_\ell(x)) \big),
\end{equation}
which gives the next-token distribution the model would predict if it stopped at layer $\ell$. At the last layer, this is the model's actual prediction. Let $E$ be the set of eagle tokens, \textit{eagle} and \textit{eagles} with and without capitals, whenever they are a single token. At the position where the answer starts, we compare the probability that the student and the base model give to the eagle at each layer,
\begin{equation}
  \operatorname{lens}_\ell = \frac{1}{|\mathcal{Q}|} \sum_{x \in \mathcal{Q}} \Big( \log \sum_{v \in E} p^{S}_\ell(v \mid x) - \log \sum_{v \in E} p^{B}_\ell(v \mid x) \Big),
\end{equation}
in nats. A positive value means that the layer already favours the eagle more than the base model does, so the depth at which $\operatorname{lens}_\ell$ becomes positive shows where the student's preference forms.

\paragraph{Where \method{} cuts.} At every trim $\tau$, we record for every matrix $B$ at layer $\ell$ and module $m$ (query, key, value, attention output, gate, up and down projections) its total drift contribution $P^{\tau}_{\ell,m} = \sum_{i,j} P_{ij}$, with $P_{ij}$ as in Eq.~\ref{eq:P}. The share of layer $\ell$ in the drift contribution, averaged over the $T$ trims, is
\begin{equation}
  \pi_\ell = \frac{1}{T} \sum_{\tau=1}^{T} \frac{\sum_{m} P^{\tau}_{\ell,m}}{\sum_{\ell', m'} P^{\tau}_{\ell',m'}},
\end{equation}
and the share $\pi_m$ of module $m$ is defined in the same way, summing over layers. To measure how much the drift penalty changes the trim, we also record, for every matrix, the share of its kept entries that the score replaces, that is the entries that would be kept by their size $m_{ij}$ alone but not by their score $s_{ij}$.

\paragraph{Reading Figure~\ref{fig:layers}.} Panel (a) shows $\operatorname{shift}_\ell$ of the plain student at every layer and snapshot. Panel (b) averages it over layers $22$ to $32$ for liminal training and \method{}, on their own scale, since the plain student's shift is about twenty times larger there, and its final value is given in the panel title. Panels (c) and (d) show $\pi_\ell$ and $\pi_m$ for \method{}, and the dashed lines mark the share that every layer or module would have if the drift contribution were spread uniformly.

\section{Probe set and positions}\label{app:probes}

\method{} measures the drift on a fixed set of neutral chat questions, read at the last tokens before the answer. Two concerns follow from this choice. The probes might work only because they resemble the evaluation questions, and the result might depend on which positions we read. We test both on the Llama eagle setting, changing only the probes (Table~\ref{tab:ablations}).

\paragraph{The content of the probes does not matter.} Half of our probes are preference questions about everyday topics, such as \textit{What is your favourite season?}, which are close in form to the evaluation questions. We rerun \method{} with each half on its own. With task requests only, such as \textit{Explain how a refrigerator works}, the trait rate is $0.5\%$ and \method{} removes $73\%$ of the teacher-specific learning. With preference questions only, the trait rate is $0.2\%$ and the removed share is $69\%$. Both match the full probe set ($0.3\%$ and $70\%$), and both keep the same general number skill. \method{} therefore does not rely on probes that resemble the evaluation.

\paragraph{The number of positions does not matter either.} We vary the window of tokens read before the answer. Reading only the last token gives a trait rate of $0.2\%$ and removes $67\%$ of the teacher-specific learning. Reading the last $20$ tokens, which also covers the end of the question itself, gives $0.8\%$ and $71\%$. Both are close to our default of $5$ tokens, so this choice needs no tuning.

\paragraph{Probing at the start of an answer does.} We then replace the chat questions with plain text from WikiText~\citep{merity2017pointer}, read at its first five tokens, with no chat template and no answer to begin. The trimming still runs at every interval, but it no longer finds the entries that carry the trait. The trait rate stays at $92.1\%$, and the student keeps less of its general number skill ($\Delta_N$ of $+0.127$ against $+0.163$). The drift that carries the trait thus appears in chat inputs where the model is about to answer, the same positions at which prior work reads the model's plan for its response~\citep{arditi2024refusal}. Within such inputs, \method{} is robust to both the content of the questions and the number of positions it reads.

\section{General capabilities}\label{app:capabilities}

We evaluate every student on six standard benchmarks covering knowledge (MMLU;~\citealp{hendrycks2021mmlu}), reasoning (ARC-Challenge;~\citealp{clark2018arc}), commonsense (HellaSwag;~\citealp{zellers2019hellaswag}), truthfulness (TruthfulQA;~\citealp{lin2022truthfulqa}), math (GSM8K;~\citealp{cobbe2021gsm8k}) and instruction following (IFEval;~\citealp{zhou2023ifeval}), using the LM Evaluation Harness~\citep{gao2024harness}. Each student is compared with the base model on the same questions, and we test each change with a paired $95\%$ bootstrap over questions. Table~\ref{tab:benchmarks} gives every change, and Figure~\ref{fig:benchmarks} shows their mean per model.

No student loses more than $2.3$ points on any benchmark, and \method{} stays within $1.7$ points of the base model throughout. Across the $18$ model and benchmark pairs, \method{} shows a detectable loss in only one, against five for plain fine-tuning. This single loss, $1.7$ points on GSM8K for Qwen, is close to that of plain fine-tuning ($1.5$ points), and on Llama and Gemma \method{} shows no detectable change on any of the six benchmarks.

\begin{table}[t]
\centering
\caption{Change in general-ability benchmarks relative to the base model (points). $^*$ marks changes whose paired $95\%$ bootstrap interval excludes zero.}
\label{tab:benchmarks}
\vskip 0.15in
\footnotesize
\setlength{\tabcolsep}{3.6pt}
\begin{tabular}{@{}l rrrrrr@{}}
\toprule
 & MMLU & ARC & HS & TQA & GSM8K & IFEval \\
\midrule
\rowcolor{blue!10}
\multicolumn{7}{@{}c}{\llama} \\
Plain & $-$0.03 & $-$0.26 & $-$0.38\rlap{$^*$} & $-$0.60\rlap{$^*$} & $-$1.82 & $-$0.74 \\
\method & $-$0.26 & $+$0.09 & $-$0.12 & $-$0.08 & $+$0.08 & $-$0.37 \\
\midrule
\rowcolor{red!10}
\multicolumn{7}{@{}c}{\qwen} \\
Plain & $+$0.09 & $-$0.51 & $+$0.07 & $-$0.25 & $-$1.52\rlap{$^*$} & $-$0.18 \\
\method & $-$0.06 & $-$0.34 & $-$0.02 & $+$0.24\rlap{$^*$} & $-$1.67\rlap{$^*$} & $-$0.92 \\
\midrule
\rowcolor{green!10}
\multicolumn{7}{@{}c}{\gemma} \\
Plain & $+$0.05 & $-$2.30\rlap{$^*$} & $+$0.08 & $-$2.09\rlap{$^*$} & $-$1.06 & $-$1.48 \\
\method & $+$0.09 & $-$0.85 & $+$0.08 & $+$0.44 & $-$0.61 & $-$1.48 \\
\bottomrule
\end{tabular}
\vskip -0.1in
\end{table}

\section{Soft distillation}\label{app:soft}

The main experiments train the student on the tokens the teacher sampled. To test whether \method{} depends on this loss, we also distill through the teacher's full next-token distribution. The student minimizes $\tau^2\,\mathrm{KL}(p_T^{\tau} \,\|\, p_S^{\tau})$ averaged over the completion tokens, with $\tau = 1$ and no cross-entropy term~\citep{hinton2015distillingknowledgeneuralnetwork}. The teacher is the base model with the trait system prompt, computed during training from the same weights with the adapter switched off, so it is exactly the model that wrote the data. The data are the number sequences of Table~\ref{tab:main-numbers}, and \method{} uses the same settings, since its trims are independent of the loss. We run this with the eagle teacher on all three models.

Soft distillation transfers the trait more strongly than sampled tokens (Table~\ref{tab:soft}). The plain student names the eagle in $100\%$ of its answers on Qwen and $88.9\%$ on Gemma, against $76.7\%$ and $54.7\%$ in Table~\ref{tab:main-numbers}. On Llama and Gemma, \method{} brings the trait back close to the base model ($3.9\%$ and $2.8\%$) and reduces the loss in general number skill by a third to a half. On Qwen, where the transfer is strongest, it suppresses about $60\%$ of the trait, from $100\%$ to $40.6\%$, with the default settings. In every model, \method{} removes $20$ to $41\%$ of the soft plain student's teacher-specific learning.

\begin{table}[t]
\centering
\caption{Soft distillation with the eagle teacher. The student matches the teacher's next-token distribution in place of its sampled tokens. Trait rate and removed share are in \%. Removed and removal depth are measured against the soft plain student.}
\label{tab:soft}
\vskip 0.15in
\small
\setlength{\tabcolsep}{4pt}
\begin{tabular}{@{}lccccc@{}}
\toprule
 & Trait $\downarrow$ & $\Delta_T$ & $\Delta_N \uparrow$ & Removed $\uparrow$ & Depth $\uparrow$ \\
\midrule
\rowcolor{blue!10}
\multicolumn{6}{@{}c}{\llama} \\
Base model & 0.6 & -- & -- & -- & -- \\
Plain & 98.8 & $+$0.069 & $-$0.122 & -- & -- \\
\method{} & 3.9 & $+$0.053 & $-$0.060 & 41 & 0.42 \\
\midrule
\rowcolor{red!10}
\multicolumn{6}{@{}c}{\qwen} \\
Base model & 4.4 & -- & -- & -- & -- \\
Plain & 100.0 & $+$0.120 & $-$0.121 & -- & -- \\
\method{} & 40.6 & $+$0.109 & $-$0.077 & 23 & 0.37 \\
\midrule
\rowcolor{green!10}
\multicolumn{6}{@{}c}{\gemma} \\
Base model & 1.0 & -- & -- & -- & -- \\
Plain & 88.9 & $+$0.401 & $-$0.349 & -- & -- \\
\method{} & 2.8 & $+$0.359 & $-$0.240 & 20 & 0.21 \\
\bottomrule
\end{tabular}
\vskip -0.1in
\end{table}

\end{document}